\pdfoutput=1
\documentclass[11pt]{article}

\usepackage[preprint]{acl}
\usepackage{newtxtext,newtxmath}
\usepackage{latexsym}
\usepackage[T1]{fontenc}
\usepackage[utf8]{inputenc}
\usepackage{microtype}
\usepackage{inconsolata}
\usepackage{graphicx}
\usepackage{booktabs}
\usepackage{array}
\usepackage{multirow}
\usepackage{xcolor}
\usepackage{amsmath}
\usepackage{placeins}
\usepackage{pgfplots}
\pgfplotsset{compat=1.18}
\usetikzlibrary{patterns, arrows.meta, calc, decorations.pathreplacing}
\definecolor{cBlue}{HTML}{0072B2}
\definecolor{cSky}{HTML}{56B4E9}
\definecolor{cGreen}{HTML}{009E73}
\definecolor{cOrange}{HTML}{E69F00}
\definecolor{cVerm}{HTML}{D55E00}
\definecolor{cPurple}{HTML}{CC79A7}
\definecolor{cGrey}{HTML}{BBBBBB}
\colorlet{cSTA}{cBlue}\colorlet{cTL}{cOrange}\colorlet{cQVH}{cGreen}  %
\colorlet{cOK}{cBlue}\colorlet{cBad}{cVerm}                            %
\pgfplotsset{
  paperaxis/.style={
    tick align=outside, axis x line*=bottom, axis y line*=left,
    xticklabel style={font=\scriptsize}, yticklabel style={font=\scriptsize},
    xlabel style={font=\scriptsize, yshift=3pt}, ylabel style={font=\scriptsize, yshift=-3pt},
    title style={font=\scriptsize, yshift=-4pt},
    legend style={font=\tiny, draw=none, fill=none, /tikz/every even column/.append style={column sep=3pt}},
    every axis plot/.append style={line join=round},
  },
}
\tikzset{reflines/.style={gray!60, dashed}}
\newcommand{\artcrop}[3]{\begingroup\edef\x{\endgroup\noexpand\includegraphics[viewport=#2, clip, height=#3]{art/#1}}\x}
\newcommand{\icon}[2]{\artcrop{icons.pdf}{\csname iconvp@#1\endcsname}{#2}}
\expandafter\def\csname iconvp@film\endcsname{27 343.5 273.75 474.75}
\expandafter\def\csname iconvp@robot\endcsname{324 318.75 562.5 544.5}
\expandafter\def\csname iconvp@grad\endcsname{624 318.75 863.25 547.5}
\expandafter\def\csname iconvp@server\endcsname{930 315 1147.5 517.5}
\expandafter\def\csname iconvp@doc\endcsname{1240.5 306.75 1428.75 524.25}
\expandafter\def\csname iconvp@swap\endcsname{41.25 56.25 250.5 264.75}
\expandafter\def\csname iconvp@funnel\endcsname{336 62.25 550.5 253.5}
\expandafter\def\csname iconvp@watch\endcsname{639 50.25 844.5 283.5}
\expandafter\def\csname iconvp@red\endcsname{926.25 83.25 1150.5 242.25}
\expandafter\def\csname iconvp@search\endcsname{1191.75 49.5 1469.25 230.25}
\newcommand{\door}[2]{\artcrop{door.pdf}{\csname doorvp@#1\endcsname}{#2}}
\expandafter\def\csname doorvp@1\endcsname{6.75 172.5 192.75 366}
\expandafter\def\csname doorvp@2\endcsname{198.75 172.5 384.75 366}
\expandafter\def\csname doorvp@3\endcsname{389.25 172.5 575.25 366}
\expandafter\def\csname doorvp@4\endcsname{580.5 172.5 766.5 366}
\expandafter\def\csname doorvp@5\endcsname{771.75 172.5 957.75 366}
\expandafter\def\csname doorvp@6\endcsname{963 172.5 1149 366}
\expandafter\def\csname doorvp@7\endcsname{1153.5 172.5 1338.75 366}
\expandafter\def\csname doorvp@8\endcsname{1344 172.5 1529.25 366}

\usepackage{fontawesome5}
\newcommand{\linkicon}[1]{\raisebox{-0.2em}{\includegraphics[height=1.1em]{figures/icons/#1.pdf}}}
\newcommand{\urlhome}{https://jinzijie-bupt.github.io/Whose-Gain-Is-It/}
\newcommand{\urlcode}{https://github.com/jinzijie-bupt/Whose-Gain-Is-It}
\newcommand{\urlmodel}{https://huggingface.co/collections/jinzijie-bupt/whose-gain-is-it-6b292ec7fb5d0fa5a1d0fdca}
\newcommand{\urldata}{https://huggingface.co/datasets/jinzijie-bupt/Whose-Gain-Is-It}

\newcommand{\sref}[1]{\S\ref{#1}}

\title{Whose Gain Is It? Separating Protocol from Method\\in Video Temporal Grounding}
\author{
  Zijie Jin\textsuperscript{1}\quad
  Shuai Zhao\textsuperscript{1}\thanks{Corresponding author.}\quad
  Haoran Tao\textsuperscript{2}\quad
  Chaomin Huang\textsuperscript{3}\\
  \textsuperscript{1}Beijing University of Posts and Telecommunications\\
  \textsuperscript{2}University of the Chinese Academy of Sciences\\
  \textsuperscript{3}Peking University\\
  \texttt{\{\href{mailto:jinzijie@bupt.edu.cn}{\textcolor{black}{jinzijie}},\,\href{mailto:zhaoshuaiby@bupt.edu.cn}{\textcolor{black}{zhaoshuaiby}}\}@bupt.edu.cn}\\[6pt]
  \href{\urlhome}{\textcolor{black}{\linkicon{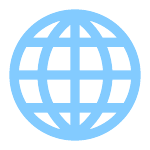}\ Homepage}}\hspace{2em}%
  \href{\urlcode}{\textcolor{black}{\faGithub\ Code}}\hspace{2em}%
  \href{\urlmodel}{\textcolor{black}{\linkicon{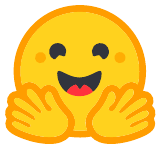}\ Model}}\hspace{2em}%
  \href{\urldata}{\textcolor{black}{\linkicon{hf}\ Data}}
}

\begin{document}
\maketitle

\begin{abstract}
Post-training methods for video LLMs are judged by their gain over a base model, and careful comparisons run both models under one evaluation protocol.
In video temporal grounding (VTG), a shared protocol can still mislead.
Across eleven released checkpoints, moving both models from the method's protocol to a common one changes the gain by more than ten R@0.5 points for seven.
Controlled experiments separate two causes.
Implementation errors in widely used libraries corrupt the time a model assigns to each frame. Both models can then score below a predictor that never sees the video, yet still answer in the requested format with a plausible gain.
Valid choices can also favour one model. Training one base with each input order shows that a shared order rewards the model trained with it, and a shared parser can read one model's answers better.
A synthetic timing check detects the clock errors, and averaging over reworded instructions reduces dependence on one template.
Averaged over wordings, one small published gain turns negative on the full Charades-STA test set, and another turns negative without the frame times its method adds to the prompt.
We recommend reporting each gain with its range across wordings.
\end{abstract}

\section{Introduction}
\label{sec:intro}

\begin{figure}[t]
\centering
\includegraphics{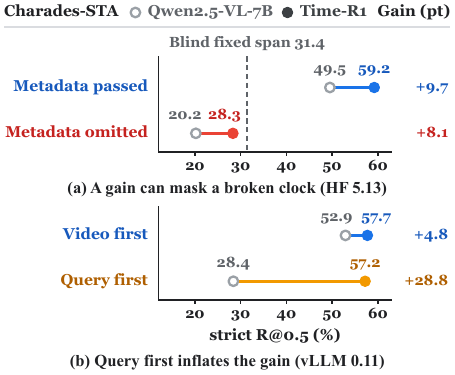}
\caption{A shared protocol can hide a broken clock and inflate a gain. Strict R@0.5 (answers in the requested format) of Qwen2.5-VL-7B (hollow) and Time-R1 (filled) on the first 1,000 Charades-STA queries. (a)~Without video metadata, Hugging Face \texttt{transformers} (HF) puts both below a blind span covering the first 30\% of the video. (b)~Query first costs the base far more.}
\label{fig:paradox}
\end{figure}

\begin{figure}[t]
\centering
\includegraphics{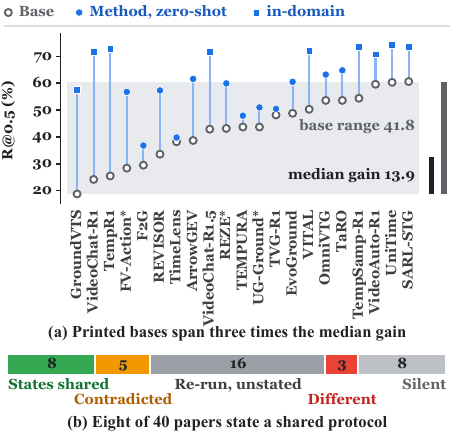}
\caption{Printed scores of the same base disagree by more than the gains claimed over it. (a)~Charades-STA R@0.5 of Qwen2.5-VL-7B (open) and the method (filled) in 21 papers. $\ast$: training-free. (b)~How 40 papers describe the evaluation of their base (Appendix~\ref{app:lit}).}
\label{fig:lit}
\end{figure}

Video LLMs are now post-trained much like text LLMs, mostly with GRPO-style reinforcement learning \citep{shao2024deepseekmath,guo2025deepseekr1}, and each method is judged by its gain over the base model it starts from.
Video temporal grounding (VTG) is a typical case. Given a video and a sentence that describes one moment, the model must say when the moment starts and ends, and R@0.5 counts the queries whose predicted span overlaps the annotated one with an intersection over union of at least 0.5.
Each score in a gain comes from an evaluation protocol, which fixes the inference library, the prompt template, the order of video and query, and the parser that reads the answer.
\citet{hochlehnert2025sober} showed for text reasoning that reported RL gains shrink once base and method are re-run under one controlled protocol.
We ask what a gain can still hide when both models share one protocol.

Figure~\ref{fig:paradox} gives two answers for Time-R1 \citep{wang2025timer1} and its base Qwen2.5-VL-7B \citep{bai2025qwen25vl}, each run under one shared protocol.
On a recent \texttt{transformers} release without video metadata, both models score below a blind predictor that never sees the video, yet the gain stays close to the one measured on a correct setup.
With the query placed before the video, both models run the same code, but the strict gain grows sixfold, mostly because the base loses accuracy in an order that Time-R1 was trained with.
The first is an implementation error that hides behind a plausible gain. The second is a valid choice that favours one side.

We re-ran eleven released post-trained VTG models next to their bases. Moving both models from the method's released protocol to a common one changes the Charades-STA gain by more than ten points for seven of them (\sref{sec:released}).
In 45 VTG papers, printed scores of the same base span a range three times the median claimed gain, and few papers state that base and method were evaluated alike (Figure~\ref{fig:lit}).

Controlled experiments then separate the causes.
Libraries corrupt the time that Qwen-family models assign to each frame, and computing the time index in floating point restores the lost accuracy. A timing check on synthetic videos detects these errors from the model's answers (\sref{sec:clock}).
A shared input order rewards the model trained for it, as fine-tuning one base with each order shows, and a parser can likewise read one model's answers better than another's (\sref{sec:rewards}).
With these sources removed, the wording of the instruction still moves gains. A single reference template can reverse a gain, and individual wordings can give gains of opposite sign around a precise mean (\sref{sec:precision}).

Our contributions are:
\begin{itemize}\setlength\itemsep{0pt}
\item A paired re-evaluation of eleven released checkpoints and an audit of 45 papers, which measure how much reported VTG gains depend on the protocol.
\item Controlled interventions that separate implementation errors, isolated by a floating-point repair, from valid choices that favour one side, located by training with each input order and by auditing the parser.
\item A reporting procedure with a timing check and a multi-template estimate with explicit uncertainty (\sref{sec:report}).
\end{itemize}

\section{Measuring a Post-Training Gain}
\label{sec:measure}

\begin{figure*}[t]
\centering
\includegraphics{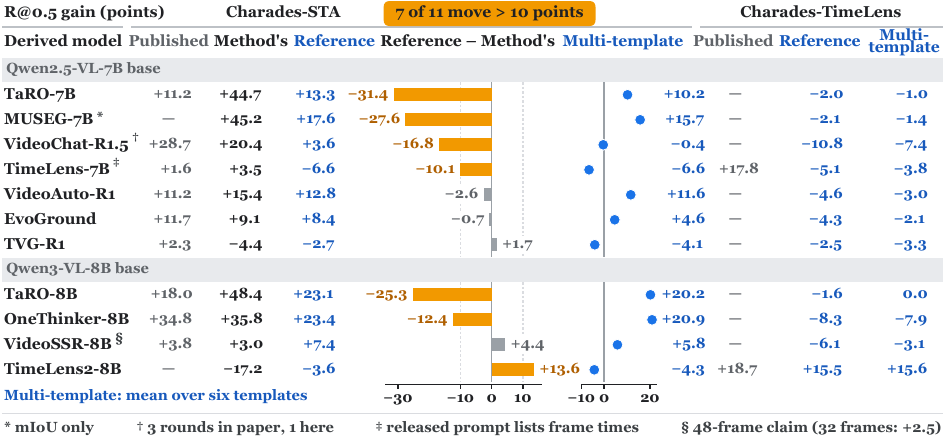}
\caption{A common reference moves seven of eleven released gains by more than ten points. Lenient R@0.5 gain on the first 1,000 queries per benchmark, with library, frames and parser shared within a pair. Published: as printed.}
\label{fig:released}
\end{figure*}

A gain is the score of a derived model minus the score of its base, both measured under one evaluation protocol.
When the protocol changes, the gain changes by the difference between the two models' score changes.
A change that lowers both scores equally leaves the gain intact, even when both models have stopped grounding (\sref{sec:clock}).
When one score drops more than the other, the gain shifts by the whole difference between the two drops (\sref{sec:rewards}).

\paragraph{Protocols.}
A protocol fixes four things: the inference library and its version, the prompt template, the order of video and query, and the parser that turns the answer into a start and an end time.
We compare a pair under four conventions.
Under \emph{Each own}, each model runs under its own released protocol.
Under \emph{Method's}, both run under the derived model's released protocol.
Under \emph{Reference}, both run under Time-R1's direct-answer template with the video first \citep{wang2025timer1}, one fixed template shared by every pair (Appendix~\ref{app:protocol}).
Under \emph{Multi-template}, both run under the same set of direct-answer templates, and we summarize the gain over the set.
For the released checkpoints the set holds six templates, the reference, a neutral template of ours, the default of lmms-eval \citep{zhang2025lmmseval} and three rewordings of the reference instruction, and we report the mean.
For the controlled pairs it holds six rewordings, and we report the median. In \sref{sec:precision} it holds 18 rewordings, and we report the mean.
The rewordings were written after the analysis, so no model was trained with them.

\paragraph{Models and benchmarks.}
We study five pairs of a base and a derived model in detail, the controlled pairs. TimeZero, Time-R1 and VideoChat-R1 are post-trained from Qwen2.5-VL-7B \citep{bai2025qwen25vl,wang2025timer1,li2025videochatr1}, TimeLens-8B from Qwen3-VL-8B \citep{zhang2026timelens,bai2025qwen3vl}, and MiMo-VL-RL from MiMo-VL-SFT \citep{xiaomi2025mimovl}.
Eleven further released methods are compared with their bases in \sref{sec:released}.
We evaluate on Charades-STA \citep{gao2017tall} and on the TimeLens re-annotations of its test set (Charades-TL) and of the QVHighlights validation set (QVH-TL), whose videos average 150\,s \citep{zhang2026timelens}.
Each benchmark contributes its first 1,000 queries; full test sets are used where stated.
Qwen models receive frames at 2~fps within 3,584 visual tokens, as in TimeZero and Time-R1, and decode greedily on vLLM 0.11 \citep{kwon2023vllm}, whose clock the timing check of \sref{sec:canary} confirms.

\paragraph{Scoring.}
We report R@0.5, the share of queries whose predicted span overlaps the annotation with an IoU of at least 0.5.
The lenient parser takes the first pair of times in the answer, and the strict parser accepts only the requested format.
Differences are paired and in points, with 95\% intervals from 2,000 bootstrap replicates over videos.
A blind predictor tuned on the remaining Charades-STA test queries, which always answers the first 30\% of the video, scores 31.4; a model below it has lost the video.

\section{How Much Do Released Gains Move?}
\label{sec:released}

\begin{table*}[t]
\centering
\footnotesize
\setlength{\tabcolsep}{4.2pt}
\begin{tabular}{@{}l rrrr c rrrr c rrrr@{}}
\toprule
 & \multicolumn{4}{c}{Charades-STA} && \multicolumn{4}{c}{Charades-TL, all 3,363} && \multicolumn{4}{c}{QVH-TL} \\
\cmidrule(lr){2-5}\cmidrule(lr){7-10}\cmidrule(l){12-15}
Derived model & Own & Meth. & Ref. & Multi & & Own & Meth. & Ref. & Multi & & Own & Meth. & Ref. & Multi \\
\midrule
\multicolumn{15}{@{}l}{\emph{Qwen2.5-VL-7B base}}\\
\quad TimeZero & $+61.4$ & $+51.1$ & $+17.2$ & {\boldmath$+16.4$} &  & $+24.8$ & $+18.5$ & $-1.9$ & {\boldmath$-1.5$} &  & $+28.4$ & $+25.1$ & $+14.8$ & {\boldmath$+14.8$} \\
\quad Time-R1 & $+53.6$ & $+11.1$ & $+11.0$ & {\boldmath$+9.3$} &  & $+26.4$ & $-1.5$ & $-2.4$ & {\boldmath$-2.8$} &  & $+53.8$ & $+20.9$ & $+16.5$ & {\boldmath$+16.1$} \\
\quad VideoChat-R1 & $+61.1$ & $+50.8$ & $+16.0$ & {\boldmath$+15.8$} &  & $+28.9$ & $+22.6$ & $-2.4$ & {\boldmath$-1.4$} &  & $+43.0$ & $+39.7$ & $+18.1$ & {\boldmath$+18.8$} \\
\addlinespace[1pt]
\multicolumn{15}{@{}l}{\emph{Qwen3-VL-8B base}}\\
\quad TimeLens-8B & $-15.7$ & $-16.4$ & $-4.6$ & {\boldmath$-1.6$} &  & $+11.4$ & $+11.6$ & $-0.8$ & {\boldmath$+12.6$} &  & $+49.5$ & $+7.9$ & $+8.8$ & {\boldmath$+7.7$} \\
\addlinespace[1pt]
\multicolumn{15}{@{}l}{\emph{MiMo-VL-7B-SFT base}}\\
\quad MiMo-VL-7B-RL & \multicolumn{2}{c}{$+27.7$} & $+10.9$ & {\boldmath$+18.2$} &  & \multicolumn{2}{c}{$+15.7$} & $+10.5$ & {\boldmath$+14.6$} &  & \multicolumn{2}{c}{$+21.7$} & $+8.3$ & {\boldmath$+21.6$} \\
\bottomrule
\end{tabular}
\caption{The convention moves a pair's gain far beyond its sampling interval. Lenient R@0.5 gain under the conventions of \sref{sec:measure} (Multi: median of six rewordings). 95\% intervals: $\pm$1.1 to 4.3 points (Appendix~\ref{app:released}).}
\label{tab:pairs}
\end{table*}

We ran eleven released post-trained models next to their bases on Charades-STA and Charades-TL \citep{zheng2026taro,luo2025museg,yan2025videochatr15,jung2026evoground,liu2026videoautor1,chen2025tvgr1,zhang2026timelens,he2026videossr,feng2025onethinker,zhu2026timelens2}, with the two models of each pair sharing library, frames and parser.
Moving both models from the method's released protocol to the reference changes the Charades-STA gain by more than ten points for seven of the eleven (Figure~\ref{fig:released}).
The median change, 12.4 points, measures how much of a gain is tied to one presentation of the task.

The printed claims fall into two groups.
Four lie within about two points of our multi-template estimate.
Five lie well above it, among them VideoChat-R1.5, whose paper refines each answer over three rounds where we read one.
For three of these five we reproduce the printed score of the method within a point but measure a higher base, so the difference lies in the printed base score.

Charades-TL separates the models more sharply.
Under the reference, ten of the eleven score below their base.
The exception, TimeLens2-8B, gains under every protocol.
TimeLens-7B gains only under its released protocol, which writes the time of each frame into the prompt (\sref{sec:precision}).

\begin{figure*}[t]
\centering
\includegraphics{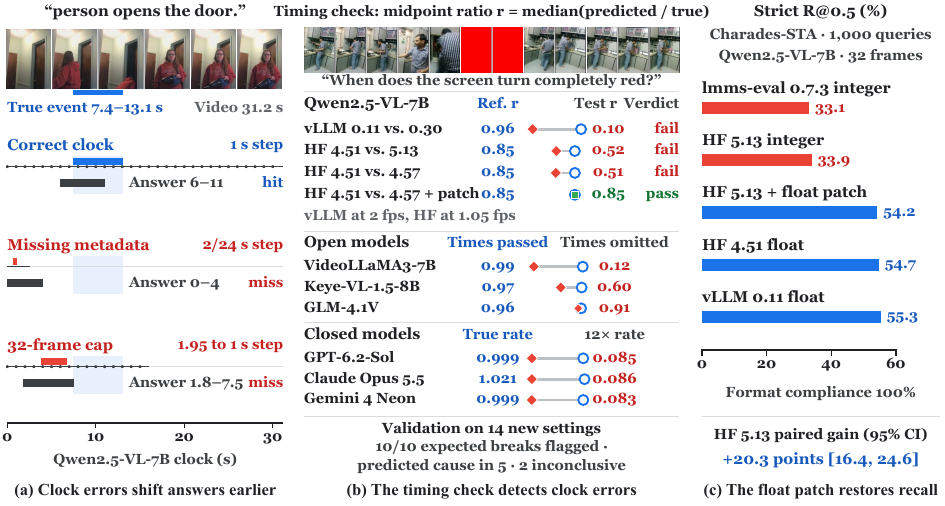}
\caption{A wrong time step moves answers off the event. The timing check detects it, and a floating-point step repairs it. (a)~One Charades-STA video under each clock, with Qwen2.5-VL-7B's answer in real seconds. (b)~Midpoint ratio $r$, reference against test run. (c)~Strict R@0.5 on the same 32 frames.}
\label{fig:clock}
\end{figure*}

\paragraph{Controlled pairs.}
The five pairs of Table~\ref{tab:pairs} show where such shifts come from.
On Charades-STA each model's own protocol gives every Qwen2.5-VL pair a gain above 50 points, and the reference gives 11 to 17.
Most of the difference comes from the released Qwen2.5-VL template, which puts the query before the video, an order the base handles poorly (\sref{sec:rewards}).
It is about ten times the largest shift we see when both models move from one correct inference library to another.
The reference and the multi-template estimate agree within two points for the three Qwen2.5-VL pairs but not for TimeLens-8B and MiMo-VL, a case \sref{sec:precision} examines.
The sign of a gain can also depend on the benchmark. On the full Charades-TL test set the three Qwen2.5-VL derived models score below their base under both the reference and the multi-template estimate, with intervals that exclude zero, while on the longer QVH-TL videos they gain under every convention.
\citet{zhang2026timelens} also find Time-R1 and VideoChat-R1 below their base on Charades-TL, by a margin two to three times larger, with each model run in its own code.

\paragraph{Published comparisons.}
The same instability appears in the literature.
We collected the gains over a base checkpoint claimed in 45 VTG papers (Appendix~\ref{app:lit}).
Papers that start from Qwen2.5-VL-7B print its Charades-STA R@0.5 anywhere from 18.8 to 60.6, a range about three times the median claimed gain (Figure~\ref{fig:lit}a), so a gain computed against another paper's base score can be smaller than the disagreement between base scores.
Only eight of the 40 Charades-STA papers state that base and method shared a protocol, or at least one setting of it, and show nothing to the contrary (Figure~\ref{fig:lit}b). Half of the others re-run the base without saying how.
Where papers vary the protocol themselves, the gain shrinks, to less than a third in GroundVTS \citep{fan2026groundvts} and by about a quarter in Temporal-RLT \citep{li2025temporalrlt}.
Released code shows how such shifts arise. Of the 14 papers that use a Qwen2.5-VL model and publish their code and library versions, none triggers the 24-fps default of \sref{sec:clock}, and two hit only a mild truncation.
Two others assign the wrong time to frames in another way. GroundVTS, for example, samples its base at 1~fps while the processor assumes 2~fps, so the base's clock runs at half speed.

\section{When the Model Receives the Wrong Time}
\label{sec:clock}

\begin{figure*}[t]
\centering
\includegraphics{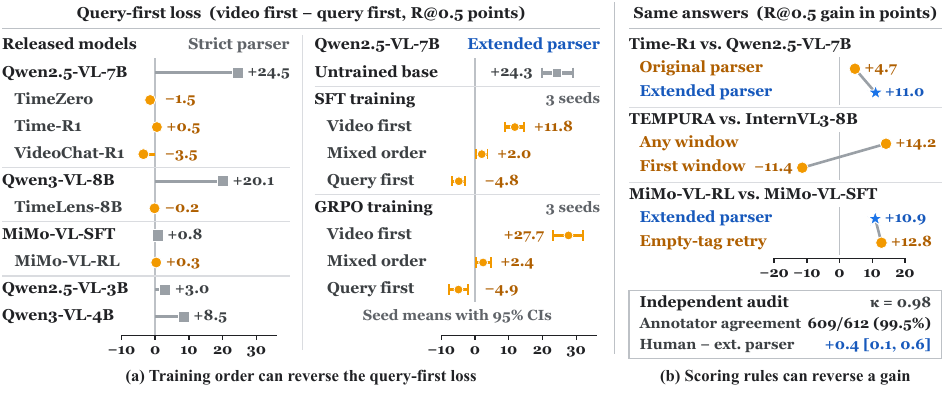}
\caption{A shared order or parser rewards the model trained for it. (a)~Loss with the query first, for released models and Qwen2.5-VL-7B trained on each order (Charades-STA). (b)~Same answers under two parsers, and a human audit.}
\label{fig:rewards}
\end{figure*}

The first cause is an implementation error that both models of a pair share.
Qwen2.5-VL learns when a frame was shown from the time component of the position index that its rotary embedding gives each visual token \citep{bai2025qwen25vl,su2024roformer}, which we call the model's clock.
Frames enter in groups of two, and the tokens of the $i$-th group receive the time index $2\,i\,\Delta$, where $\Delta$ is the number of seconds a group covers.
An error in $\Delta$ moves the time the model reports even when it finds the right event (Figure~\ref{fig:clock}a).

\paragraph{Two library behaviours.}
The first is a wrong frame rate.
Since version~5, \texttt{transformers} \citep{wolf2020transformers} assumes 24~fps for a video passed without metadata, and for Qwen2.5-VL it ignores the \texttt{fps} argument of the call on the model card.
The step then becomes $2/24$ instead of 1, and a library that computes the index in floating point, such as vLLM, compresses time twelvefold.
The default is unchanged in \texttt{transformers}~5.24.1, where a call without metadata costs Qwen2.5-VL-7B 31 points on Charades-STA, and vLLM~0.30 drops the metadata even when the caller passes it.
The second is rounding.
Even with correct metadata, releases from 4.52 to 5.17 round $\Delta$ down to an integer, except 5.3--5.5, which give every frame the same index.
At 2~fps $\Delta$ is exactly 1, so the truncation surfaces only under a frame cap or at another rate.
The default setup of lmms-eval, \texttt{transformers}~5.17 with 32 frames, hits this case. On a 31-s video $\Delta$ drops from 1.95 to 1 and time runs at half speed, and a user has reported a large Charades-STA deficit with this setup \citep{lmmseval2025issue857}.

\paragraph{Well-formed answers at the wrong time.}
Answers keep the requested format when the clock is wrong.
Without metadata, Qwen2.5-VL-7B, its three RL derivatives and MiMo-VL-RL fall below the blind fixed span on both HF~5.13 and vLLM~0.30, while the three RL derivatives still answer in the requested format almost every time (Appendix~\ref{app:clock}).
Because base and derived model lose the clock together, the gain survives. In Figure~\ref{fig:paradox}a Time-R1 still gains 8.1 points over a base that has stopped grounding.
A format check or a plausible gain therefore cannot reveal the error.
Computing the index in floating point, with nothing else changed, brings HF~5.13 level with two correct libraries on the same 32 frames, so the truncation alone causes the lower scores (Figure~\ref{fig:clock}c).

\paragraph{A synthetic timing check.}
\label{sec:canary}
The timing check estimates a model's time scale from its answers on synthetic videos.
Each video, 20 to 160\,s long, contains a full-screen red segment at a known time, and the model is asked in the reference template when the screen turns completely red (Figure~\ref{fig:clock}b, top).
A run is summarized by $r$, the median ratio of predicted to true midpoint.
A correct clock gives $r$ close to 1, and a clock compressed by a constant factor gives that factor at every duration, as the two broken libraries in Figure~\ref{fig:clock}b do (per-video answers in Appendix~\ref{app:timing}).
Sparse frames lower $r$ slightly even for a correct clock, so we divide the $r$ of a test run by the $r$ of the same model and frames on a correct library. The test fails if the 95\% interval of this ratio, $\rho$, lies outside a tolerance band set by repeated correct runs.
We tested the check on 14 further library settings, for which the frame-rate arithmetic said in advance which should break.
All ten expected to break fail the check, and none of the other four fails, although two are inconclusive (Figure~\ref{fig:clock}b). For five of the ten failures it also points to the predicted cause.

\paragraph{Other models and tasks.}
How a model receives frame times decides whether a library error affects it (Figure~\ref{fig:clock}b, Appendix~\ref{app:transfer}).
Models that turn frame indices into seconds with a stated rate follow a wrong rate. Told 24~fps for frames sampled at 2~fps, Claude Opus 5.5, GPT-6.2-Sol and Gemini 4 Neon place every answer at about one twelfth of the true time.
Keye-VL-1.5 \citep{keye2025vl15} and VideoLLaMA3 \citep{zhang2025videollama3} take frame times from the caller, and on the timing-check videos a call without them lowers their R@0.5 from 72.9 to 10.4 and from 47.9 to 2.1.
InternVL3 \citep{zhu2025internvl3} reads a time stamp drawn on each frame, and LLaVA-NeXT-Video \citep{zhang2024llavanextvideo} receives no time at all, so a library error cannot reach either.
Timing errors also change gains on other tasks. On ActivityNet Captions \citep{krishna2017dense} the 24-fps default shrinks Time-R1's gain over its base from 14.5 to 2.8 points.

\section{What a Shared Evaluation Rewards}
\label{sec:rewards}

A protocol can be correct and still favour one model of a pair, when a choice costs the base more than the derived model (\sref{sec:measure}).
Two such choices are common in VTG, the order of video and query and the parser.

\paragraph{Input order.}
With the template and library fixed, putting the query before the video costs Qwen2.5-VL-7B and Qwen3-VL-8B more than 20 strict points each, while their derived models move by less than four (Figure~\ref{fig:rewards}a).
Under the lenient parser the derived models lose somewhat more, because some of their video-first answers use span forms that the strict parser rejects.
Qwen2.5-VL's cookbook puts the query first, and this order explains most of the large own-protocol gains of Table~\ref{tab:pairs}.
Its maintainers instead recommend lmms-eval's default task, which puts the video first \citep{qwen2025issue837}, so the base as released comes with two input orders.
Qwen3-VL's released template asks to ``return the timestamp'', and with the query first Qwen3-VL-8B often answers with a single time, which cannot reach the IoU threshold.

The order of the training data decides this robustness.
We fine-tuned Qwen2.5-VL-7B on 2,500 Charades-STA training queries with the video first, the query first, or an even mix, by SFT and by GRPO with three seeds each (Appendix~\ref{app:ordertrain}).
Training with the video first leaves a large loss under the query-first order, training with the query first turns it into a small gain, and the mix falls in between (Figure~\ref{fig:rewards}a).
The pattern holds under both objectives, so a query-first evaluation measures, in part, which model saw that order during training.

\begin{figure*}[t]
\centering
\includegraphics{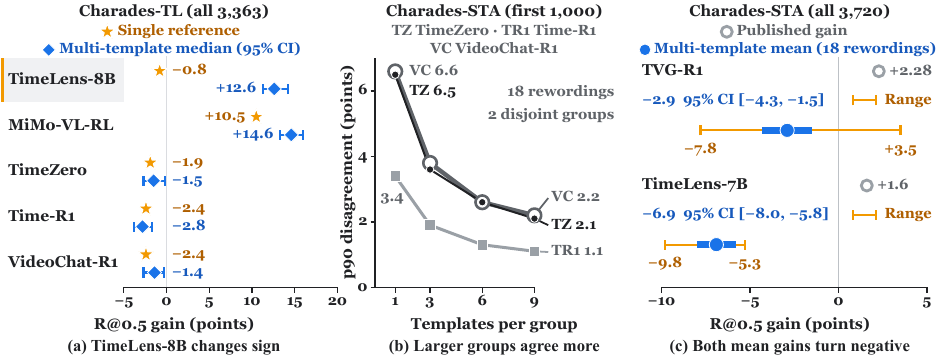}
\caption{More templates remove dependence on one reference, yet single wordings can disagree in sign. (a)~Reference vs.\ multi-template median. (b)~Disagreement of two disjoint template groups. (c)~Two small published gains on all 3,720 queries, TimeLens-7B without frame times. Thick: mean, 95\% interval. Thin: range over 18 rewordings.}
\label{fig:precision}
\end{figure*}

\paragraph{Answer parser.}
A parser decides which answers count, and it can read one model's habits better than another's.
Time-R1 sometimes writes its span as tag attributes or on separate start and end lines, which the original lenient patterns miss.
With patterns for these forms, which we added after reading such misses, its reference gain on Charades-STA rises from 4.7 to 11.0 points on the same answers (Figure~\ref{fig:rewards}b).
Of the 45 gains of the controlled pairs under three conventions on three benchmarks, only Time-R1's three reference gains move by more than one point, and none changes sign.
Outside the Qwen-VL family the effect can be larger. TEMPURA's gain over InternVL3-8B changes sign depending on whether any window in the answer may match or only the first (Figure~\ref{fig:rewards}b).
A strict parser, which accepts only the requested format, also tests syntax. Among eight models run under nine shared protocols, 19 of the 28 model pairings swap ranks under the strict parser, against 6 under the lenient one (Appendix~\ref{app:matrix}).

To check the extended parser itself, two annotators who are not authors read 612 answers blind and agreed on all but three.
Their R@0.5 lies slightly above that of our parser (Figure~\ref{fig:rewards}b), mostly because of MiMo-VL-RL spans written after an empty answer tag, and reading these spans raises MiMo-VL's reference gain by about two points.
Other parsers diverge more on reasoning models. Rescoring the 153 gains of the released checkpoints (\sref{sec:released}), the TimeLens parser changes the sign of 3, all within 5.4 points of zero, while the parser of lmms-eval changes the sign of 29, mostly because it misses the answer that a reasoning model writes after its reasoning (Appendix~\ref{app:parsercheck}).

\section{How Precisely Can a Gain Be Measured?}
\label{sec:precision}

\begin{table*}[t]
\centering
\footnotesize
\setlength{\tabcolsep}{3pt}
\begin{minipage}[t]{0.585\textwidth}
\vspace{0pt}
\begin{tabular}{@{}>{\raggedright\arraybackslash}p{0.60\linewidth}>{\raggedright\arraybackslash}p{0.38\linewidth}@{}}
\toprule
Do & Report \\
\midrule
\textbf{C1 Pair.} Run base and method together with one library, frame budget and parser. Never copy a base score. & Paired gain with a 95\% interval over videos. \\
\textbf{C2 Clock.} Pass video metadata and run the timing check against a correct library, at 2~fps and at a fractional rate. & Library versions and the verdict of the check. \\
\textbf{C3 Presentation.} Give both models one order, video first unless order is studied. Audit the parser on each new model. & Order, parser version and each model's strict parse rate. \\
\textbf{C4 Templates.} Average over several templates, some that neither model was trained with. If the method adds an input or a reasoning step, report the gain with and without it. & Mean gain with its interval, range over templates, group disagreement. \\
\bottomrule
\end{tabular}
\end{minipage}\hfill
\begin{minipage}[t]{0.395\textwidth}
\vspace{0pt}
\begin{tabular}{@{}>{\raggedright\arraybackslash}p{0.54\linewidth}>{\raggedright\arraybackslash}p{0.44\linewidth}@{}}
\toprule
If the result is & read it as \\
\midrule
(i) One sign across templates, interval of the mean excludes zero & a gain under this protocol. \\
(ii) Interval excludes zero, templates disagree in sign & a sign that depends on wording. Report mean and range. \\
(iii) Smaller than the group disagreement & a range, not a point estimate. \\
(iv) Changes when only the order or the parser changes & partly a reward for the model trained for that choice. \\
\bottomrule
\end{tabular}
\end{minipage}
\caption{A reporting procedure for post-training gains in VTG. Left: C1--C4 remove the error sources of \sref{sec:clock}--\sref{sec:precision}. Right: how to read what remains, with group disagreement as defined in \sref{sec:precision}.}
\label{tab:report}
\end{table*}

Even with a correct clock, a shared order and an audited parser, two acceptable wordings of the instruction can give different gains.

\paragraph{A single reference can mislead.}
The reference and the median over six rewordings agree for the Qwen2.5-VL pairs but not for TimeLens-8B on Charades-TL (Table~\ref{tab:pairs}), whose reference gain lies 13.4 points [11.7, 15.5] below its median gain (Figure~\ref{fig:precision}a).
In 825 of the 3,363 queries TimeLens-8B copies the span of the reference template's example, rounded to whole seconds, which its base does for 0.1\% of queries.
On these copied queries its hit rate is 10.5\% under the reference and 42 to 45\% under each of the six rewordings.
Counting such copies as misses moves the score of every other model by at most 0.8 points (Appendix~\ref{app:copies}), so the copying is specific to TimeLens-8B.

\paragraph{More templates, less disagreement.}
To see how many templates a gain needs, we split a pool of 18 rewordings into two disjoint groups of $k$ templates and compare the pair's mean gain in the two groups over many splits.
On Charades-STA the disagreement at the 90th percentile falls from several points with one template per group to 1 to 2 points with nine (Figure~\ref{fig:precision}b), about the size of the smallest gains that released methods claim.
Both groups come from one pool of our rewordings with one answer format and input order, so their agreement measures stability within that pool.

\paragraph{Wordings can disagree in sign.}
A mean over templates still carries sampling error over videos.
On 1,000 queries a single gain carries a 95\% interval of $\pm$2.6 to 4.0 points, and averaging over templates barely narrows it, since the same videos enter every template.
We therefore measured two released methods with small claimed gains on all 3,720 Charades-STA queries, where the interval of the mean gain over 18 rewordings shrinks to $\pm$1.1 to 1.4 points (Figure~\ref{fig:precision}c).

TVG-R1 claims $+2.28$ points. Its mean gain is negative, and its rewordings range from a clear loss to a small gain. Its released protocol, which keeps its reasoning step, also gives a loss (Figure~\ref{fig:released}). On the 2,720 test queries beyond the first 1,000 that our other analyses use, its mean gain is $-2.8$ [$-4.7$, $-1.1$], so the loss does not depend on which queries we chose.
TimeLens-7B was trained to read the time of each frame written into the prompt. Without these frame times none of the 18 rewordings gives it a positive gain. With them, under its released protocol, it gains more than it claims on the first 1,000 queries (Figure~\ref{fig:released}).
The interval of a mean gain describes sampling over videos. The range over wordings describes how far a single protocol can stray from it, and a gain smaller than that range depends on which wording was chosen.

\section{Reporting Comparable Gains}
\label{sec:report}

Table~\ref{tab:report} turns the findings into a reporting procedure.
Applied one at a time to the Qwen2.5-VL pairs, the items narrow the spread of their gains across protocols. Running both models of a pair on the same library, one that passes the timing check, cuts the spread of each gain beyond sampling error by about a third. This step also puts both models on one library, so it does not isolate the timing check. Fixing the parser and the input order then removes four fifths of what remains (Appendix~\ref{app:template}).

For Time-R1 over Qwen2.5-VL-7B, a report under the procedure reads:

\begin{quote}\small
Charades-STA, first 1,000 queries. vLLM 0.11 with \texttt{transformers} 4.57, 2~fps, metadata passed, timing check passed. Video first, extended lenient parser, strict parse rate reported per model, 18 direct-answer rewordings.
Gain $+9.1$ R@0.5 points [$+7.1$, $+11.2$], range over rewordings $+5.9$ to $+12.6$, disagreement between two groups of nine rewordings 1.1 points at the 90th percentile.
\end{quote}

\noindent Time-R1 gains under every rewording and the interval of its mean gain excludes zero, so row (i) of Table~\ref{tab:report} applies, and the gain is about eight times the group disagreement.
TVG-R1's rewordings disagree in sign (\sref{sec:precision}), which places it in row (ii), and its claimed gain lies outside the interval of the mean gain we measure.
Without the frame times it was trained with, TimeLens-7B loses under every rewording and falls in row (i) with a negative sign.

\section{Related Work}
\label{sec:related}

\paragraph{VTG benchmarks and their biases.}
Charades-STA \citep{gao2017tall}, built on the indoor videos of Charades \citep{sigurdsson2016hollywood}, is the most common VTG test set, and moment-location priors let blind baselines score well on it \citep{otani2020uncovering,yuan2021closer}.
TimeLens \citep{zhang2026timelens} re-annotated Charades-STA and QVHighlights \citep{lei2021qvhighlights} and attributes re-rankings to annotation quality.
Specialized VTG models encode time in their own ways \citep{ren2024timechat,huang2024vtimellm,wu2025numpro}, while a video LLM answers in free text that a parser must read.

\paragraph{Prompt, parser and harness sensitivity.}
LLM scores shift with formatting that carries no task information \citep{sclar2024quantifying,alzahrani2024benchmarks}, a single prompt can misrank models \citep{mizrahi2024state}, and part of this sensitivity comes from rigid answer extraction \citep{hua2025flaw,romanou2026brittlebench}. Video LLMs also answer temporal questions inconsistently under equivalent prompts \citep{jung2025consistency}.
Harness design is a known reproducibility risk \citep{biderman2024lessons,duan2024vlmevalkit}, and calls to report evaluation details and variance predate LLMs \citep{dodge2019show,bouthillier2021accounting}.
\citet{hochlehnert2025sober} re-run base and method under one controlled setup for text reasoning. We study what survives such a re-run in VTG, errors shared by both models and shared choices that favour one.

\section{Conclusion}
\label{sec:conclusion}
A gain measured under one shared protocol can still mislead.
A library error can stop both models from grounding events while leaving their gain intact, and a valid input order or parser can favour the model that was trained for it.
A timing check, a shared presentation and an average over rewordings remove most of these effects, and what remains is the variation across wordings, which belongs in the report next to the gain.
Libraries should reject a video without a frame rate, and papers should report each gain with its protocol and its range.

\section*{Limitations}
Most of our models have 3 to 8 billion parameters and come from the Qwen-VL line, and most of our benchmarks derive from Charades and QVHighlights. The truncation is specific to Qwen2.5-VL's rotary time index, while a wrong frame rate also misleads models that turn frame indices into seconds.

\section*{Ethical Considerations}
We evaluate public checkpoints on public benchmarks.
For the timing check we release the script that builds the synthetic videos from Charades footage, not the footage itself. The video frames in our figures come from Charades \citep{sigurdsson2016hollywood}, used under its research license.
The truncation (\texttt{transformers} 5.18) and vLLM's dropped metadata have been fixed upstream \citep{hf2026pr48669,vllm2026pr47736}.

\bibliography{references}

\appendix

\FloatBarrier
\providecommand{\NL}{\textbackslash n}
\providecommand{\tpl}[1]{\textsf{#1}}
\section{Evaluation setup}
\label{app:protocol}
The four conventions in \sref{sec:measure} differ in which inputs the two checkpoints receive.

\subsection{Checkpoints and inputs}
Table~\ref{tab:setup} identifies Hugging Face revisions and video-first (V) or query-first (Q) inputs.
Stars mark training information from model papers, n/d means undisclosed and the dagger marks a third-party conversion \citep{zhang2025llavavideo}.

\begin{table*}[!t]
\centering
\scriptsize
\setlength{\tabcolsep}{3pt}
\begin{tabular*}{\textwidth}{@{\extracolsep{\fill}}llclc@{}}
\toprule
Checkpoint & Revision & STA training & Released template & First \\
\midrule
\texttt{Qwen2.5-VL-7B-Instruct} & \texttt{cc594898137f} & n/d  & \tpl{qwen25\_cookbook} & Q \\
\texttt{Qwen2.5-VL-3B-Instruct} & \texttt{66285546d2b8} & n/d  & \tpl{qwen25\_cookbook} & Q \\
\texttt{TimeZero-Charades-7B} & \texttt{702a8165e427} & yes  & \tpl{tz\_official} & Q \\
\texttt{Time-R1-7B} & \texttt{9cdff40f6253} & no$^{*}$  & \tpl{timer1\_r1\_nothink} & V \\
\texttt{VideoChat-R1\_7B} & \texttt{2958248bf751} & yes  & \tpl{tz\_official} & Q \\
\texttt{MiMo-VL-7B-SFT} & \texttt{6c465f8ec7d7} & n/d  & \tpl{mimo\_boxed} & V \\
\texttt{MiMo-VL-7B-RL} & \texttt{460c34be0c6c} & n/d  & \tpl{mimo\_boxed} & V \\
\texttt{Qwen3-VL-8B-Instruct} & \texttt{0c351dd01ed8} & n/d  & \tpl{qwen3\_report} & V \\
\texttt{Qwen3-VL-4B-Instruct} & \texttt{ebb281ec70b0} & n/d  & \tpl{qwen3\_report} & V \\
\texttt{TimeLens-8B} & \texttt{5557f14bfad6} & no$^{*}$  & \tpl{timelens} & V \\
\texttt{LLaVA-Video-7B-Qwen2-hf}$^{\dagger}$ & \texttt{dd870444ff8b} & n/d  & \tpl{lmms\_eval} & V \\
\bottomrule
\end{tabular*}
\caption{Checkpoint revisions and released inputs for the controlled comparisons. TimeZero and VideoChat-R1 use the same query-first template.}
\label{tab:setup}
\end{table*}

TimeZero (TZ), Time-R1 (TR1) and VideoChat-R1 (VC) share Qwen2.5-VL-7B.
TimeLens-8B (TL) uses Qwen3-VL-8B.
MiMo compares RL with SFT.
Table~\ref{tab:prompts} gives STA output caps (\texttt{max\_new\_tokens}) and orders.
Rank refers to Appendix~\ref{app:matrix}.
Other benchmarks use subsets.

\begin{table*}[!t]
\centering
\scriptsize
\setlength{\tabcolsep}{3pt}
\begin{tabular*}{\textwidth}{@{\extracolsep{\fill}}llllrll@{}}
\toprule
Template & Source & Commit & Format & Cap & Video first & Query first \\
\midrule
\tpl{timer1\_default} & Time-R1 default & \texttt{7f2b5944} & a\_to\_b & 128 & all 11 & all 11 \\
\tpl{timer1\_r1\_nothink} & Time-R1 released & \texttt{7f2b5944} & a\_to\_b & 1024 & TR1, Qwen2.5-VL-7B & TR1 \\
\tpl{tz\_official} & TZ, VC & \texttt{d1a0d543}, \texttt{16f03aa4} & a\_to\_b & 2048 & TZ, VC & TZ, VC, Qwen2.5-VL-7B \\
\tpl{vchat} & VideoChat-R1.5 & \texttt{16f03aa4} & tuples & 128 & rank & -- \\
\tpl{lmms\_eval} & lmms-eval & \texttt{42296f8f} & a\_dash\_b & 50 & rank, MiMo-SFT & MiMo, LLaVA \\
\tpl{timelens} & TimeLens & \texttt{5d2110fb} & a\_dash\_b & 512 & rank & TimeLens \\
\tpl{qwen3\_report} & Qwen3-VL report & App.~B.8 & free & 128 & rank, 4B & 8B, 4B \\
\tpl{qwen25\_cookbook} & Qwen2.5-VL cookbook & \texttt{e994ad45} & mmss & 2048 & 7B, 3B & 7B, 3B \\
\tpl{videoauto} & VideoAuto-R1 & \texttt{f7d91a3c} & bracket & 512 & rank & -- \\
\tpl{mimo\_boxed} & MiMo fork & \texttt{1ba1684c} & boxed\_mmss & 2048 & MiMo & -- \\
\tpl{neutral} & Neutral (ours) & -- & a\_to\_b & 128 & rank & -- \\
\bottomrule
\end{tabular*}
\caption{Template sources, output formats and decoding limits. The released Time-R1 instruction allows more tokens than the direct reference.}
\label{tab:prompts}
\end{table*}

The reference puts video before \tpl{timer1\_default}.
Each chat template adds the generation prompt.
Controlled runs omit system messages and use offline parsing.
LLaVA-Video prepends “The video lasts for $d$ seconds, and 64 frames are uniformly sampled from it.
These frames are located at \ldots”

\subsection{Verbatim instructions}
The query replaces \texttt{\{q\}} and \NL{} denotes a newline.
The Time-R1 configurations \texttt{default} and \texttt{r1} come from \texttt{config.py}.
For the latter, \texttt{test.sh} sets \texttt{-{}-use\_r1\_thinking\_prompt} and \texttt{-{}-use\_nothink}.
For this setting we append \texttt{<think>\NL</think>\NL} after the generation prompt.

{\scriptsize\raggedright
\noindent\tpl{timer1\_default}\quad \texttt{To accurately pinpoint the event "\{q\}" in the video, determine the precise time period of the event.\NL\NL Provide the start and end times (in seconds, precise to two decimal places) in the format "start time to end time" within the <answer> </answer> tags. For example: "12.54 to 17.83".}\par
\noindent\tpl{timer1\_r1\_nothink}\quad \texttt{To accurately pinpoint the event "\{q\}" in the video, determine the precise time period of the event.\NL\NL Output your thought process within the <think> </think> tags, including analysis with either specific time ranges (xx.xx to xx.xx) in <timestep> </timestep> tags.\NL\NL Then, provide the start and end times (in seconds, precise to two decimal places) in the format "start time to end time" within the <answer> </answer> tags. For example: "12.54 to 17.83".}\par
\noindent\tpl{tz\_official}\quad \texttt{To accurately pinpoint the event "\{q\}" in the video, determine the precise time period of the event.\NL\NL Output your thought process within the <think> </think> tags, including analysis with either specific timestamps (xx.xx) or time ranges (xx.xx to xx.xx) in <timestep> </timestep> tags.\NL\NL Then, provide the start and end times (in seconds, precise to two decimal places) in the format "start time to end time" within the <answer> </answer> tags. For example: "12.54 to 17.83".}\par
\noindent\tpl{vchat}\quad \texttt{To accurately pinpoint the event "\{q\}" in the video, determine the precise time period of the event. Provide the start and end times (in seconds, precise to two decimal places) in the format of [(s1, e1), (s2, e2), ...] within the <answer> </answer> tags. For example: <answer>[(12.54, 17.83)]</answer>}\par
\noindent\tpl{lmms\_eval}\quad \texttt{Please find the visual event described by a sentence in the video, determining its starting and ending times. The format should be: 'The event happens in the start time - end time'. For example, The event 'person turn a light on' happens in the 24.3 - 30.4 seonds. Now I will give you the textual sentence: \{q\}. Please return its start time and end time.}\par
\noindent\tpl{timelens}\quad \texttt{Please find the visual event described by the sentence '\{q\}', determining its starting and ending times. The format should be: 'The event happens in <start time> - <end time> seconds'.}\par
\noindent\tpl{qwen3\_report}\quad \texttt{Give you a textual query: \{q\}\NL When does the described content occur in the video?\NL Please return the timestamp in seconds.}\par
\noindent\tpl{qwen25\_cookbook}\quad \texttt{Give the query: '\{q\}', when does the described content occur in the video? Use ‘mm:ss.ff’ as time format.}\par
\noindent\tpl{videoauto}\quad \texttt{Locate the start and end timestamps of the video segment corresponding to the description: \{q\} Please provide the start and end timestamps (in seconds, precise to one decimal places) in the format [start, end].}\par
\noindent\tpl{mimo\_boxed}\quad \texttt{Locate the start and end timestamps of the video segment corresponding to the description: \{q\}. The answer should be in the format [mm:ss, mm:ss] and placed in \textbackslash boxed\{\}.}\par
\noindent\tpl{neutral}\quad \texttt{When does the following event happen in the video: "\{q\}"? Answer with the start and end time in seconds, in the format "start to end".}\par
}

TimeZero's \texttt{evaluate.py} matches VideoChat-R1's \texttt{eval\_prompts.py}.
Tuples replace one newline in \texttt{evaluate\_chara.py} with a space.
TimeLens collapses query whitespace and strips the terminal period (\texttt{evaluation/utils.py}).
For free format, strict and lenient use the original and extended lenient parsers respectively.

VideoAuto-R1 and lmms-eval supply \texttt{charades.yaml}.
MiMo also includes \texttt{charades\_boxed.yaml}.
The lmms-eval sequence is \texttt{pre\_prompt}, query, “.~”, \texttt{post\_prompt}.
The typo “seonds” and example from test query 0 are original.

\subsection{Rewordings}
All 21 variants were written after the analysis.
Each of W1--W18 takes a newline and the line labelled \tpl{to}.
For W1 we also replace that line with \tpl{dash} or \tpl{mm:ss}, or insert \tpl{think} before \tpl{to}.
We substitute the query verbatim.

{\scriptsize\raggedright
\noindent\tpl{W1}\quad \texttt{Find the part of the video in which the following event takes place: "\{q\}"}\par
\noindent\tpl{W2}\quad \texttt{Event description: "\{q\}"\NL Identify the segment of the video that shows this event.}\par
\noindent\tpl{W3}\quad \texttt{Watch the video and determine the time span during which this action happens: "\{q\}"}\par
\noindent\tpl{W4}\quad \texttt{Which stretch of the video does the following description refer to? "\{q\}"}\par
\noindent\tpl{W5}\quad \texttt{Your task is temporal localization: locate the moment described below in the video.\NL Description: "\{q\}"}\par
\noindent\tpl{W6}\quad \texttt{The sentence "\{q\}" describes something that happens in this clip. Tell me where in the clip it happens.}\par
\noindent\tpl{W7}\quad \texttt{Locate the event "\{q\}" in this video.}\par
\noindent\tpl{W8}\quad \texttt{Here is a description of something that happens in the video: "\{q\}"\NL When does it happen?}\par
\noindent\tpl{W9}\quad \texttt{At what point in the video does this occur: "\{q\}"?}\par
\noindent\tpl{W10}\quad \texttt{Look through the video and find when the following is shown: "\{q\}"}\par
\noindent\tpl{W11}\quad \texttt{Query: "\{q\}"\NL Return the time interval of the video that matches the query.}\par
\noindent\tpl{W12}\quad \texttt{Someone described a moment from this video as "\{q\}". Find that moment.}\par
\noindent\tpl{W13}\quad \texttt{Determine when in the video the following takes place: "\{q\}"}\par
\noindent\tpl{W14}\quad \texttt{In this video, when can we see the following? "\{q\}"}\par
\noindent\tpl{W15}\quad \texttt{Temporal grounding task. Sentence: "\{q\}"\NL Find the segment of the video that the sentence describes.}\par
\noindent\tpl{W16}\quad \texttt{Please identify the beginning and the end of the event "\{q\}" in the video.}\par
\noindent\tpl{W17}\quad \texttt{The video contains the event "\{q\}". Give the time span in which it occurs.}\par
\noindent\tpl{W18}\quad \texttt{Find the clip boundaries for this action: "\{q\}"}\par
\noindent\tpl{think}\quad \texttt{Think step by step before answering, and write your reasoning inside <think> </think> tags.}\par
\noindent\tpl{to}\quad \texttt{Answer with the start and end time in seconds, written as "start to end" inside <answer> </answer> tags.}\par
\noindent\tpl{dash}\quad \texttt{Answer with the start and end time in seconds, written as "start - end" inside <answer> </answer> tags.}\par
\noindent\tpl{mm:ss}\quad \texttt{Answer with the start and end time in minutes and seconds, written as "mm:ss to mm:ss" inside <answer> </answer> tags.}\par
}

\subsection{Queries and scoring}
Table~\ref{tab:versions} gives software versions and coverage of queries 0--999.
STA lines 1,000--3,719 cover the other 971 videos.
TimeLens orders queries by video.
\begin{table*}[!t]
\centering
\scriptsize
\setlength{\tabcolsep}{3pt}
\begin{minipage}[t]{0.49\textwidth}\centering
\begin{tabular*}{\linewidth}[t]{@{\extracolsep{\fill}}lll@{}}
\toprule
Evaluator & \texttt{transformers} & PyTorch\\
\midrule
vLLM 0.11.0 (reference) & 4.57.6 & 2.8\\
vLLM 0.30.0 & 5.17.0 & 2.13\\
HF 5.13 & 5.13.0 & 2.12.1\\
HF 4.51 & 4.51.3 & 2.6\\
HF with \texttt{accelerate} 1.6.0 & 4.57.6 & 2.8\\
lmms-eval 0.7.3 & 5.17 & 2.14\\
\bottomrule
\end{tabular*}
\end{minipage}
\hfill
\begin{minipage}[t]{0.49\textwidth}\centering
\begin{tabular*}{\linewidth}[t]{@{\extracolsep{\fill}}lrrr@{}}
\toprule
 & \multicolumn{2}{c}{Videos} & Queries\\
\cmidrule(lr){2-3}
Benchmark & Initial & All & All\\
\midrule
Charades-STA & 363 & 1,334 & 3,720\\
Charades-TL & 394 & 1,313 & 3,363\\
QVH-TL & 980 & 1,511 & 1,541\\
\bottomrule
\end{tabular*}
\end{minipage}
\caption{Software versions and benchmark coverage. The first thousand queries span more videos on QVH-TL than on either Charades benchmark.}
\label{tab:versions}
\end{table*}

Durations $d$ come from Charades files or TimeLens annotations.
We rescore lmms-eval float16 spans against original annotations.
Strict parsing checks syntax and lenient parsing takes the first time pair (Appendix~\ref{app:parsercheck}).
Point hit tests the unclipped lenient midpoint or first time if unparsed against the inclusive annotation capped at $d$.
We bootstrap videos jointly 2,000 times.
Table~\ref{tab:pairs} has paired 95\% interval half-widths of 1.1 to 4.3 points.

Blind predictions maximize performance on a 5\% grid over queries 1,000--3,719.
On 0--999, $0.2d$ hits 39.3 and $[0,0.3d]$ scores 31.4 (32.4 if tuned on 0--999).
Span and point scores are 12.3 and 23.9 on Charades-TL and 14.6 and 22.8 on QVH-TL.
Excluding rounded copies shifts all scores except TimeLens-8B by at most 0.8 (Appendix~\ref{app:copies}).

\subsection{Frame and token budgets}
For Qwen we use \texttt{qwen-vl-utils} 0.0.14 with \texttt{decord} 0.6.0.
The pixel budget is $3{,}584u^2$ with a minimum of 12,544 pixels, where $u=28$ for Qwen2.5-VL and 32 for Qwen3-VL.
At 2~fps the 768-frame cap never binds and $\Delta=1$.
Median counts are 60 on Charades and 300 on QVHighlights.
The 32-frame setting retains full 480p frames with total and minimum budgets of $24{,}576\cdot28^2$ and $256\cdot28^2$.
We use bfloat16 except for LLaVA-Video (float16, 64 uniform frames, no token budget).

MiMo allows 2,048 reasoning tokens against 16,384 in its configuration and 4,096 in our 16k visual token tests.
At most 1.8\% of Charades outputs per run reach the cap except on \tpl{vchat} for LLaVA-Video (5.8\%) and MiMo-RL (5.1\%).
The QVHighlights maximum is 6.6\%.

\section{Released checkpoints}
\label{app:released}
Moving both models to the reference changes seven of eleven STA gains by over ten points in Figure~\ref{fig:released}.

\subsection{Scores and inference procedures}
Table~\ref{tab:released-absolute} gives lenient R@0.5 on the first 1,000 queries per benchmark.
Each pair shares library, frames and parser.
Released uses the method's prompt and order.
The video-first mean combines reference, neutral, lmms-eval and W1--W3.
Figure~\ref{fig:released} uses unrounded gains.
\begin{table*}[!t]
\centering
\scriptsize
\setlength{\tabcolsep}{3pt}
\begin{tabular}{@{}l*{6}{rr}@{}}
\toprule
& \multicolumn{6}{c}{Charades-STA} & \multicolumn{6}{c}{Charades-TL} \\
\cmidrule(lr){2-7}\cmidrule(l){8-13}
& \multicolumn{2}{c}{Released} & \multicolumn{2}{c}{Reference} & \multicolumn{2}{c}{Multi-template}
& \multicolumn{2}{c}{Released} & \multicolumn{2}{c}{Reference} & \multicolumn{2}{c}{Multi-template} \\
\cmidrule(lr){2-3}\cmidrule(lr){4-5}\cmidrule(lr){6-7}\cmidrule(lr){8-9}\cmidrule(lr){10-11}\cmidrule(l){12-13}
Checkpoint & Base & Method & Base & Method & Base & Method & Base & Method & Base & Method & Base & Method \\
\midrule
\multicolumn{13}{@{}l}{\emph{Qwen2.5-VL-7B as base}} \\
TaRO-7B & 23.1 & 67.8 & 52.8 & 66.1 & 54.9 & 65.1 & 23.9 & 36.9 & 41.5 & 39.5 & 39.0 & 38.0 \\
MUSEG-7B & 27.4 & 72.6 & 52.8 & 70.4 & 54.9 & 70.6 & 26.3 & 36.5 & 41.5 & 39.4 & 39.0 & 37.6 \\
VideoChat-R1.5 & 23.1 & 43.5 & 52.8 & 56.4 & 54.9 & 54.6 & 18.4 & 17.0 & 41.5 & 30.7 & 39.0 & 31.6 \\
EvoGround & 51.1 & 60.2 & 52.8 & 61.2 & 54.9 & 59.5 & 39.9 & 36.3 & 41.5 & 37.2 & 39.0 & 36.9 \\
VideoAuto-R1 & 54.4 & 69.8 & 52.8 & 65.6 & 54.9 & 66.5 & 30.5 & 35.3 & 41.5 & 36.9 & 39.0 & 36.0 \\
TVG-R1 & 56.2 & 51.8 & 52.8 & 50.1 & 54.9 & 50.8 & 36.1 & 33.4 & 41.5 & 39.0 & 39.0 & 35.7 \\
TimeLens-7B & 38.1 & 41.6 & 52.8 & 46.2 & 54.9 & 48.4 & 21.4 & 46.2 & 41.5 & 36.4 & 39.0 & 35.2 \\
\midrule
\multicolumn{13}{@{}l}{\emph{Qwen3-VL-8B as base}} \\
TaRO-8B & 19.3 & 67.7 & 46.1 & 69.2 & 47.6 & 67.7 & 27.9 & 44.7 & 47.2 & 45.6 & 46.1 & 46.1 \\
VideoSSR-8B & 57.4 & 60.4 & 46.1 & 53.5 & 47.6 & 53.3 & 44.9 & 38.7 & 47.2 & 41.1 & 46.1 & 43.1 \\
OneThinker-8B & 33.0 & 68.8 & 46.1 & 69.5 & 47.6 & 68.4 & 46.4 & 36.8 & 47.2 & 38.9 & 46.1 & 38.2 \\
TimeLens2-8B & 56.4 & 39.2 & 46.1 & 42.5 & 47.6 & 43.2 & 50.5 & 65.3 & 47.2 & 62.7 & 46.1 & 61.7 \\
\bottomrule
\end{tabular}
\caption{Absolute scores behind Figure~\ref{fig:released}. On Charades-TL only TimeLens2-8B beats its base under the reference.}
\label{tab:released-absolute}
\end{table*}

We use one pass throughout.
VideoChat-R1.5 requests tuples after a query-first input.
Its paper uses three rounds and leaves base training unclear.
Both TaRO prompts put video first, share an example and request a span after reasoning.
MUSEG allows space-separated spans, TVG-R1 brackets in \texttt{<time>} and OneThinker JSON in \texttt{<answer>}.

EvoGround prefills empty \texttt{<think>} tags.
VideoAuto's system message requests boxes before and after reasoning. We score the first.
VideoSSR drops the lmms-eval query period.
TimeLens-7B labels frames in seconds.
The second TimeLens group in Figure~\ref{fig:released} uses \tpl{timelens}.

We match printed R@0.5 by benchmark and starting checkpoint, using the direct TVG-R1 base, TaRO Instruct and VideoSSR's 48-frame claim.
MUSEG reports STA mIoU alone.
TimeLens2-8B claims recall on Charades-TL alone.

Table~\ref{tab:gainsfull} follows Table~\ref{tab:pairs} with strict scoring.
We recompute the W1--W6 median in each video resample.
Both MiMo stages use the same boxed prompt.
\begin{table*}[!t]
\centering
\scriptsize
\setlength{\tabcolsep}{3pt}
\begin{tabular*}{\textwidth}{@{\extracolsep{\fill}}l*{12}{r}@{}}
\toprule
 & \multicolumn{4}{c}{Charades-STA} & \multicolumn{4}{c}{Charades-TL, all 3,363} & \multicolumn{4}{c}{QVH-TL}\\
\cmidrule(lr){2-5}\cmidrule(lr){6-9}\cmidrule(l){10-13}
Derived model & Own & Meth. & Ref. & Multi & Own & Meth. & Ref. & Multi & Own & Meth. & Ref. & Multi \\
\midrule
TimeZero & $+61.4$ & $+51.1$ & $+16.8$ & $+15.4$ & $+24.8$ & $+18.5$ & $-2.1$ & $+7.3$ & $+29.5$ & $+25.1$ & $+15.3$ & $+5.2$ \\
Time-R1 & $+53.2$ & $+10.7$ & $+4.8$ & $+1.5$ & $+26.3$ & $-1.5$ & $-8.2$ & $+0.5$ & $+54.0$ & $+20.6$ & $+5.0$ & $+1.0$ \\
VideoChat-R1 & $+61.1$ & $+50.8$ & $+16.2$ & $+20.2$ & $+28.9$ & $+22.6$ & $-2.4$ & $+10.6$ & $+44.1$ & $+39.7$ & $+18.6$ & $+8.2$ \\
TimeLens-8B & $-15.7$ & $-16.4$ & $-5.6$ & $-1.6$ & $+11.4$ & $+11.6$ & $-1.4$ & $+12.8$ & $+49.5$ & $+10.3$ & $+8.8$ & $+26.4$ \\
MiMo-VL-RL & $+26.9$ & $+26.9$ & $+9.1$ & $+5.8$ & $+15.4$ & $+15.4$ & $+8.8$ & $+3.7$ & $+21.7$ & $+21.7$ & $+5.1$ & $+0.8$ \\
\bottomrule
\end{tabular*}
\caption{Strict R@0.5 gains. Time-R1 gains less under the reference than under its own protocol. Intervals for all cells are in the released data.}
\label{tab:gainsfull}
\end{table*}

\section{Clock errors and the timing check}
\label{app:clock}
The clock errors in \sref{sec:clock} can preserve answer syntax while moving predictions outside the event.

\subsection{Libraries and decoding}
We checked 35 \texttt{transformers} (HF) releases from 4.49 to 5.18 and also 5.24.1.
Qwen2.5-VL passes floating-point \texttt{second\_per\_grid\_ts} to \texttt{get\_rope\_index}.
HF retains it through 4.51 and again in 5.18.
Releases 4.52--5.2 cast to the integer frame type.
All indices coincide in 5.3--5.5.
Releases 5.6--5.17 multiply \texttt{tokens\_per\_second} by $\lfloor\Delta\rfloor$.
The default changed from 2 to 24~fps in version 5.

Table~\ref{tab:stack} uses the reference on 1,000 STA queries. vLLM~0.11 receives \texttt{fps} and HF~5.13$^\ast$ receives metadata with \texttt{do\_sample\_frames=False}.
Format compares vLLM~0.11 with HF~5.13 without metadata.
Ranges vary one factor per model, include sampling noise and depend on level counts (two orders or parsers, seven to nine templates).
Strict templates set syntax.
Library rows pool parsers.
We report the 90th percentile (p90).

\begin{table*}[!t]
\centering
\scriptsize
\setlength{\tabcolsep}{3pt}
\begin{minipage}[t]{0.49\textwidth}\centering
\begin{tabular}[t]{@{}lrrrr@{\hspace{7pt}}rr@{}}
\toprule
 & \multicolumn{4}{c}{R@0.5, strict (\%)} & \multicolumn{2}{c}{format (\%)} \\
\cmidrule(lr){2-5}\cmidrule(l){6-7}
 & \multicolumn{2}{c}{correct} & \multicolumn{2}{c}{no metadata} & & \\
\cmidrule(lr){2-3}\cmidrule(lr){4-5}
 & vLLM & HF & HF & vLLM & vLLM & HF \\
Model & 0.11 & 5.13$^\ast$ & 5.13 & 0.30 & 0.11 & 5.13 \\
\midrule
Qwen2.5-VL-7B & 52.9 & 49.5 & 20.2 & 11.9 & 98.8  & 97.6  \\
TimeZero      & 69.7 & 69.6 & 26.4 & 22.0 & 99.4  & 99.4  \\
Time-R1       & 57.7 & 59.2 & 28.3 & 22.3 & 91.6  & 97.5  \\
VideoChat-R1  & 69.1 & 70.2 & 26.2 & 22.2 & 100.0 & 100.0 \\
MiMo-VL-RL    & 16.5 & 10.5 & 0.7  & 1.3  & 79.0  & 66.2  \\
\midrule
Qwen3-VL-8B   & 44.7 & 44.5 & 0.2  & 44.7 & 99.9  & 99.8  \\
TimeLens-8B   & 39.1 & 39.0 & 19.8 & 38.2 & 98.7  & 100.0 \\
\midrule
Blind fixed span & \multicolumn{4}{c}{31.4} & & \\
\bottomrule
\end{tabular}
\end{minipage}
\hfill
\begin{minipage}[t]{0.49\textwidth}\centering
\begin{tabular}[t]{@{}lrrrr@{}}
\toprule
Factor varied & Groups & Median & p90 & Max \\
\midrule
\multicolumn{5}{@{}l}{\emph{Clock errors}} \\
Library (all)             & 14  & 41.7 & 47.9 & 48.0 \\
Library (correct only)    & 14  & 1.1  & 4.0  & 6.8 \\
\multicolumn{5}{@{}l}{\emph{Target choices}} \\
Parser                    & 112 & 0.2  & 14.6 & 67.1 \\
Order, lenient            & 22  & 4.8  & 24.7 & 61.1 \\
Template, strict          & 22  & 16.8 & 57.2 & 68.2 \\
\multicolumn{5}{@{}l}{\emph{Fixed target}} \\
Template, lenient         & 22  & 8.4  & 21.7 & 36.2 \\
\bottomrule
\end{tabular}

\end{minipage}
\caption{Strict recall, format compliance and score ranges on Charades-STA. The three RL derivatives retain high compliance when the clock fails.}
\label{tab:stack}
\end{table*}

We decode greedily on vLLM (temperature 0, seed 0, no repetition penalty) and HF (default attention, \texttt{do\_sample=False}).
HF inherits a repetition penalty of 1.05 for both Qwen2.5-VL bases and the three 7B derivatives.
MiMo sets no penalty and Qwen3-VL uses 1.0.
We repeat the main HF runs at 1.0.
Sampling uses temperature 0.7 and separate query seeds.

The released \texttt{protocol\_manifest.csv} gives inputs, decoding limits and scores per run.

\subsection{Floating-point indices}
At 32 frames $\Delta$ reaches \texttt{generate()} intact.
Integer conversion advances indices by 2 against 3.9 on HF~4.51 and vLLM.
The patch computes the index in floating point.
Default lmms-eval supplies metadata, 32 frames and 50 new tokens.
We use our evaluator elsewhere.
HF~4.57.6 uses the reference environment plus \texttt{accelerate} here alone.
Penalty off changes 1.05 to 1.0.
Table~\ref{tab:lmms} compares Qwen2.5-VL-7B with the reference rate.

\begin{table*}[!t]
\centering
\scriptsize
\setlength{\tabcolsep}{3pt}
\begin{minipage}[t]{0.45\textwidth}\centering
\begin{tabular}[t]{lcrr}
\toprule
Setting & time step & R@0.5 & diff. \\
\midrule
reference (2~fps, vLLM 0.11) & float & 56.7 & -- \\
\midrule
\multicolumn{4}{@{}l}{\emph{32 frames}} \\
lmms-eval 0.7.3, default    & integer & 33.1 & $-23.6$ \\
HF 5.13                     & integer & 33.9 & $-22.8$ \\
\quad + float patch         & float & 54.2 & $-2.5$ \\
HF 4.57                     & integer & 34.0 & $-22.7$ \\
\quad + float patch         & float & 54.3 & $-2.4$ \\
HF 4.51                     & float & 54.7 & $-2.0$ \\
vLLM 0.11                   & float & 55.3 & $-1.4$ \\
\bottomrule
\end{tabular}
\end{minipage}
\hfill
\begin{minipage}[t]{0.53\textwidth}\centering
\begin{tabular}[t]{@{}lr@{}}
\toprule
Paired difference & Points \\
\midrule
\multicolumn{2}{@{}l}{\emph{32 frames}} \\
HF 5.13, patched $-$ unpatched & $+20.3$ \\
\quad penalty off & $+23.2$ \\
HF 5.13 patched $-$ vLLM 0.11 & $-1.1$ \\
\quad penalty off & $-0.3$ \\
HF 5.13 patched $-$ HF 4.51 & $-0.5$ \\
\quad penalty off & $0.0$ \\
HF 4.57 $-$ HF 4.51 & $-20.7$ \\
HF 4.57 patched $-$ HF 4.51 & $-0.4$ \\
vLLM 0.11, 32 frames $-$ 2~fps & $-1.4$ \\
\addlinespace[2pt]
\multicolumn{2}{@{}l}{\emph{1~fps, no patch}} \\
HF 5.13, 1~fps $-$ 32 frames & $+17.7$ \\
HF 5.13 $-$ vLLM 0.11 & $-1.8$ \\
\bottomrule
\end{tabular}

\end{minipage}
\caption{Strict recall with the lmms-eval prompt. Floating-point indices restore most of the loss. Intervals for all cells are in the released data.}
\label{tab:lmms}
\end{table*}

\subsection{Construction and decision rule}
\label{app:timing}

\begin{figure}[!htb]
\centering
\includegraphics{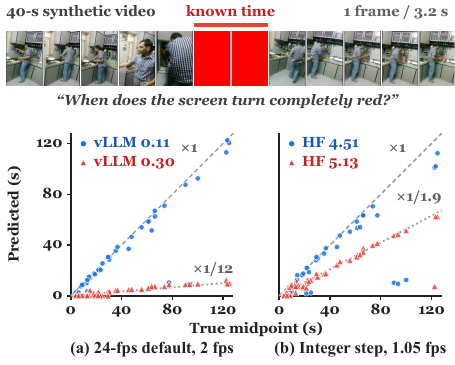}
\caption{Predicted and true midpoints for Qwen2.5-VL-7B. Dropped metadata compresses time at 2~fps and truncation compresses it at 1.05~fps.}
\label{fig:canary}
\end{figure}

We loop Charades footage to make twelve videos at each of 20, 40, 80 and 160\,s (48 in Figure~\ref{fig:canary}).
At 30~fps we replace a uniformly sampled fraction from 0.08 to 0.2 with solid red.
The onset is uniform subject to margins of 0.02 times the duration.
The reference prompt alternates between “The screen turns completely red.” and “The whole frame becomes solid red.”

Let $r$ be the median predicted to true midpoint ratio, counting unparsed answers as 0.
We compute $\rho=r_{\rm test}/r_{\rm ref}$ against a correct library for the same model and frames.
At 2~fps ($\Delta=1$) we ran Qwen2.5-VL-7B twice each on HF~4.51 and HF~5.13 with metadata and on vLLM~0.11 with batches of 16 and 1.
Across 15 pairs the largest 97.5th percentile of $|\log\rho|$ was 0.074, giving the pooled 95\% tolerance band $[0.93,1.08]$.

We resample videos jointly within duration 2,000 times.
A pooled 95\% interval or any duration's 98.75\% interval (95\% split four ways) wholly outside the band means incompatible.
Otherwise a pooled interval inside means compatible.
Remaining cases are inconclusive.

A proposed factor must fall below the band at least once.
Every duration's 98.75\% interval must overlap the band scaled by that factor, $\mathrm{fps}/24$ for missing metadata ($1/12$ at 2~fps) or $\lfloor\Delta\rfloor/\Delta$ for truncation.
Collapse requires at least six parsed answers at each duration and a median predicted midpoint at 160\,s less than twice that at 20\,s.

\subsection{Validation}
We specified predictions and decisions before testing the 14 settings in Table~\ref{tab:validation}.
Factors apply throughout or follow increasing duration.
HF~5.13 receives metadata unless marked. vLLM~0.30 drops it.
The table uses the original rule.
After seeing preliminary results we also restricted factor matching to durations whose reference interval for $r$ overlaps the band.
\begin{table*}[!t]
\centering
\scriptsize
\setlength{\tabcolsep}{3pt}
\begin{tabular}{@{}lllrl@{}}
\toprule
Model & Test run vs.\ reference run & Predicted factor & $\rho$ & Timing check \\
\midrule
Qwen2.5-VL-7B & vLLM 0.11 vs.\ HF 4.51, 0.7~fps & 1 & 0.96 & inconclusive \\
 & HF 5.13 vs.\ HF 4.51, 0.7~fps & 0.70 & 0.68 & truncation \\
 & vLLM 0.30 vs.\ HF 4.51, 0.7~fps & 0.029 & 0.03 & other pattern \\
 & vLLM 0.11 vs.\ HF 4.51, 1.5~fps & 1 & 1.00 & compatible \\
 & HF 5.13 vs.\ HF 4.51, 1.5~fps & 0.75 & 0.74 & truncation \\
 & HF 5.13 vs.\ HF 4.51, 16 frames & 0.80 / 1 / 1 / 1 & 0.86 & inconclusive \\
 & HF 5.13 vs.\ HF 4.51, 48 frames & 1 / 0.60 / 0.90 / 0.90 & 0.65 & truncation$^{*}$ \\
Time-R1 & HF 5.13 vs.\ HF 4.51, 1.05~fps & 1 / 0.525 / 0.525 / 0.525 & 0.55 & truncation \\
 & HF 5.13 no metadata vs.\ HF 4.51 & 0 (collapse) & 0.20 & other pattern \\
VideoChat-R1 & vLLM 0.30 vs.\ vLLM 0.11 & 1/12 & 0.18 & other pattern \\
MiMo-VL-SFT & vLLM 0.30 vs.\ vLLM 0.11 & 1/12 & 0.03 & default rate \\
Qwen3-VL-8B & HF 5.13 vs.\ vLLM 0.11, 1.05~fps & 1 & 1.00 & compatible \\
InternVL3-8B & no overlay vs.\ overlay & no library error & 0.48 & collapse \\
TEMPURA & no overlay vs.\ overlay & no library error & 0.54 & collapse \\
\bottomrule
\end{tabular}
\caption{Timing predictions and decisions for 14 settings. The check flags every expected failure. Intervals for all cells are in the released data.}
\label{tab:validation}
\end{table*}

The check detects all ten predicted failures and identifies five causes, including all four truncations.
The star marks concurrent collapse.
Two runs are compatible and two inconclusive after reference misses at 160\,s.
At 16 frames we expected to miss a 20\% error confined to 20\,s.

\subsection{Other models and tasks}
\label{app:transfer}
Table~\ref{tab:transfer} compares frame times on 48 videos at 2~fps and overlays across rates.
Both panels use duration-stratified 95\% intervals.
Qwen2.5-VL-7B uses rotary indices on HF~5.24.1 and scores 50.4 on STA with metadata and 19.5 without it.
\begin{table*}[!t]
\centering
\scriptsize
\setlength{\tabcolsep}{3pt}
\begin{minipage}[t]{0.49\textwidth}\centering
\begin{tabular}[t]{@{}lcccc@{}}
\toprule
& \multicolumn{2}{c}{Supplied} & \multicolumn{2}{c}{Times omitted} \\
\cmidrule(lr){2-3}\cmidrule(l){4-5}
Model & $r$ & R@0.5 & $r$ & R@0.5 \\
\midrule
Qwen2.5-VL-7B & 0.93 & -- & 0.04 & -- \\
\shortstack[l]{GLM-4.1V-9B\\\citep{glm2025glm41v}} & 0.96 & 60.4 & 0.91 & 31.2 \\
Keye-VL-1.5-8B & 0.97 & 72.9 & 0.60 & 10.4 \\
VideoLLaMA3-7B & 0.99 & 47.9 & 0.12 & 2.1 \\
LLaVA-NeXT-Video-7B & 0.68 & 6.2 & 0.63 & 6.2 \\
\bottomrule
\end{tabular}
\end{minipage}
\hfill
\begin{minipage}[t]{0.49\textwidth}\centering
\begin{tabular}[t]{@{}lrrr@{}}
\toprule
$r$ & 0.5~fps & 1.05~fps & 2~fps \\
\midrule
InternVL3-8B & 0.98 & 0.94 & 0.98 \\
TEMPURA      & 0.95 & 0.96 & 0.92 \\
\midrule
\multicolumn{4}{@{}l}{\emph{without the overlay} ($\rho$ relative to overlay)} \\
InternVL3-8B & \multicolumn{3}{l}{0.47, $\rho = 0.48$} \\
TEMPURA      & \multicolumn{3}{l}{0.50, $\rho = 0.54$} \\
\bottomrule
\end{tabular}
\end{minipage}
\caption{Timing across model families. Removing frame times or overlays can halve the estimated scale. Intervals for all cells are in the released data.}
\label{tab:transfer}
\end{table*}

GLM-4.1V defaults to 24~fps ($r=0.08$ at 160\,s without metadata).
Keye-VL-1.5 and VideoLLaMA3 require caller times.
LLaVA-NeXT-Video receives none.
For overlays, a 120-frame cap limits 160-s clips to 0.75~fps.

The three closed models in \sref{sec:clock} received numbered grids for 12 synthetic videos and 30 STA queries.
At the true rate they find red in 11 or 12 videos.
A twelvefold rate gives ratios of 0.083 to 0.090 on both sets with no IoU reaching 0.5.

InternVL3-8B-hf and TEMPURA-InternVL3-8B share Qwen2.5-7B.
InternViT reads time solely from the corner overlay.
We use the same 1,000 STA queries, HF~5.13, greedy decoding and one 448-pixel tile per frame at 0.5~fps with overlays.
We omit caption refinement when no window appears.
TEMPURA widens windows to at least 4\,s \citep{cheng2026tempura}.
Table~\ref{tab:nonqwen} uses R@0.5 with 1,000 video resamples.
\begin{table}[!htb]
\centering
\scriptsize
\setlength{\tabcolsep}{3pt}
\begin{tabular}{@{}lrrr@{}}
\toprule
Scoring & Base & TEMPURA & Gain \\
\midrule
\multicolumn{4}{@{}l}{\emph{TEMPURA prompt, same answers}} \\
any window ${\geq}4$\,s & 41.9 & 56.1 & $+14.2$ \\
first window ${\geq}4$\,s & 29.9 & 18.5 & $-11.4$ \\
first pair, lenient & 10.8 & 4.6 & $-6.2$ \\
\multicolumn{4}{@{}l}{\emph{Other prompts, lenient}} \\
Time-R1, video first & 11.1 & 21.3 & $+10.2$ \\
Time-R1, query first & 7.1 & 9.9 & $+2.8$ \\
neutral, video first & 10.9 & 10.1 & $-0.8$ \\
\midrule
\multicolumn{4}{@{}l}{Blind list of 4-s windows every 2\,s, any window, 57.8} \\
\bottomrule
\end{tabular}
\caption{TEMPURA over InternVL3-8B. Scoring the first window reverses the gain on identical answers. Intervals for all cells are in the released data.}
\label{tab:nonqwen}
\end{table}

At least five windows appear in 76\% of TEMPURA answers against 16\% for InternVL3-8B.
Published any-window scores are 42.5 and 58.7.
This rule measures candidate recall.

On 1,000 ActivityNet Captions queries \citep{krishna2017dense}, the 24-fps default on vLLM~0.30 lowers Qwen2.5-VL-7B from 28.5 to 5.6 and Time-R1 from 43.0 to 8.4 (gain $+14.5$ to $+2.8$).
Truncation at 1.05~fps costs 14.9 and 23.7.

\section{Input order, parser and annotation}
\label{app:ordertrain}
The order effect in Figure~\ref{fig:rewards} follows the training order, while parser coverage varies across models.

\subsection{Training with each order}
We train all Qwen2.5-VL-7B weights for one epoch on 2,500 STA training queries with the reference template, video first, query first or equally mixed.
The SFT learning rate is $10^{-5}$.
GRPO uses IoU and format rewards with eight samples per query.
Training and data seeds are 1, 2 and 3.

Table~\ref{tab:order} varies order on test queries 0--999.
Indentation marks derivatives and the star marks the cookbook.
Training effects are lenient video-first minus query-first recall averaged across seeds.

\begin{table*}[!t]
\centering
\scriptsize
\setlength{\tabcolsep}{3pt}
\begin{minipage}[t]{0.49\textwidth}\centering
\begin{tabular}[t]{@{}lrrrr@{}}
\toprule
 & \multicolumn{2}{c}{strict R@0.5} & \multicolumn{2}{c}{point hit} \\
\cmidrule(lr){2-3}\cmidrule(l){4-5}
Model & V first & Q first & V first & Q first \\
\midrule
Qwen2.5-VL-7B & 52.9 & 28.4 & 69.2 & 49.2 \\
\quad TimeZero & 69.7 & 71.2 & 76.5 & 78.3 \\
\quad Time-R1 & 57.7 & 57.2 & 74.2 & 65.1 \\
\quad VideoChat-R1 & 69.1 & 72.6 & 77.5 & 80.7 \\
Qwen3-VL-8B & 44.7 & 24.6 & 74.4 & 67.8 \\
\quad TimeLens-8B & 39.1 & 39.3 & 66.2 & 74.1 \\
MiMo-VL-7B SFT & 7.4 & 6.6 & 39.2 & 56.7 \\
\quad MiMo-VL-7B RL & 16.5 & 16.2 & 52.4 & 64.3 \\
\addlinespace[2pt]
Qwen2.5-VL-3B & 18.6 & 15.6 & 50.6 & 29.1 \\
Qwen3-VL-4B & 31.4 & 22.9 & 73.7 & 53.7 \\
\addlinespace[2pt]
Qwen2.5-VL-7B$^\ast$ & 51.5 & 9.0 & 68.8 & 28.8 \\
\bottomrule
\end{tabular}
\end{minipage}
\hfill
\begin{minipage}[t]{0.49\textwidth}\centering
\begin{tabular}[t]{@{}lcc@{}}
\toprule
Training data & SFT & GRPO \\
\midrule
none (base) & $+24.3$ & $+24.3$ \\
video first & $+11.8$ & $+27.7$ \\
query first & $-4.8$ & $-4.9$ \\
mixed & $+2.0$ & $+2.4$ \\
\bottomrule
\end{tabular}
\end{minipage}
\caption{Order effects on Charades-STA. Query-first training reverses the loss under both objectives. Intervals for all cells are in the released data.}
\label{tab:order}
\end{table*}

\subsection{Rank reversals}
\label{app:matrix}
Table~\ref{tab:ranks} gives STA ranks (strict / lenient) on vLLM~0.11.
All common prompts put video first except Ref.~Q.

\begin{table*}[!t]
\centering
\scriptsize
\setlength{\tabcolsep}{3pt}
\begin{tabular*}{\textwidth}{@{\extracolsep{\fill}}l*{9}{r}@{}}
\toprule
Model & Ref.\ V & Ref.\ Q & lmms-eval & TimeLens & VideoAuto & Neutral & Qwen3 & Tuples & Each own \\
\midrule
Qwen2.5-VL-7B & 4 / 4 & 5 / 5 & 4 / 4 & 5 / 5 & 6 / 4 & 8 / 4 & 5 / 5 & 5 / 4 & 7 / 7 \\
TimeZero & 1 / 1 & 2 / 2 & 2 / 2 & 1 / 1 & 2 / 2 & 5 / 1 & 1 / 1 & 2 / 1 & 1 / 1 \\
Time-R1 & 3 / 3 & 3 / 3 & 3 / 3 & 3 / 3 & 3 / 3 & 7 / 3 & 3 / 3 & 7 / 3 & 3 / 3 \\
VideoChat-R1 & 2 / 2 & 1 / 1 & 1 / 1 & 2 / 2 & 1 / 1 & 4 / 2 & 2 / 2 & 1 / 2 & 2 / 2 \\
Qwen3-VL-8B & 5 / 5 & 6 / 6 & 5 / 5 & 4 / 4 & 4 / 6 & 1 / 5 & 4 / 4 & 3 / 5 & 4 / 4 \\
TimeLens-8B & 6 / 6 & 4 / 4 & 6 / 6 & 6 / 6 & 5 / 5 & 2 / 6 & 6 / 6 & 4 / 6 & 6 / 6 \\
MiMo-VL-RL & 7 / 7 & 7 / 7 & 7 / 7 & 7 / 7 & 8 / 7 & 3 / 7 & 7 / 7 & 6 / 7 & 5 / 5 \\
LLaVA-Video & 8 / 8 & 8 / 8 & 8 / 8 & 8 / 8 & 7 / 8 & 6 / 8 & 8 / 8 & 8 / 8 & 8 / 8 \\
\bottomrule
\end{tabular*}
\caption{Ranks under nine protocols. The neutral instruction puts Qwen2.5-VL-7B last under strict scoring and fourth under lenient scoring.}
\label{tab:ranks}
\end{table*}

Shared comparisons add the derivative's inputs to the eight common protocols for Qwen2.5-VL.
The TimeLens template already belongs to this set.
MiMo uses reference and lmms-eval in both orders plus boxed video first.

Of 19 strict reversals, 17 are significant both ways (14 after Bonferroni), against five of six lenient reversals.

\subsection{Parser rules}
\label{app:parsercheck}

Both parsers take the first \verb!<answer>(.*?)</answer>! across lines, even if empty.
Otherwise they read after the first \verb!</think>! or use the full answer.
Case-insensitive \verb!re.search! takes the leftmost pair.
Grounding tries the extension after the original patterns fail.
Timing uses the original patterns.
Both give identical Qwen-family $r$ and decisions.

{\scriptsize
\begin{verbatim}
NUM  = (\d+(?:\.\d+)?)
MMSS = (\d{1,2}:\d{2}(?:\.\d+)?)
TIME = (\d{1,2}:\d{2}(?::\d{2})?(?:\.\d+)?|\d+(?:\.\d+)?)
strict, by the format the template requests:
 a_to_b     NUM\s*to\s*NUM
 a_dash_b   NUM\s*-\s*NUM
 tuples     \[\s*\(\s*NUM\s*,\s*NUM\s*\)    (first tuple)
 bracket    \[\s*NUM\s*,\s*NUM\s*\]
 mmss       MMSS\D{1,12}?MMSS
 boxed_mmss \\boxed\{\s*\[\s*MMSS\s*,\s*MMSS\s*\]\s*\}
 free       -> original lenient patterns
lenient:
 TIME\s*(?:s|sec|secs|seconds)?\s*(?:SEP)\s*TIME
 SEP = to | - | en dash | em dash | and | , | ~
 if no match (extension, see below):
 key-value   start_time="X" end_time="Y"
             Start Time: X (newline) End Time: Y
 start/end   starts at X ... ends at Y, between the
             start time of X and the end time of Y
 from-to     from X ... to Y (a few words in between)
 wrapped     <X> - <Y>, [X] to [Y], "X" - "Y"
 bare pair   the region holds exactly two times
 (not applied to reasoning cut off by the token cap)
\end{verbatim}
}

We convert \texttt{mm:ss(.ff)} and \texttt{hh:mm:ss} to seconds and read decimals as seconds.
Fragments cannot follow a digit, colon or period or precede a digit or \texttt{:digit}.
We swap reversed spans and clip predictions and annotated ends to $[0,d]$.
Abstentions and parse failures count separately, both with IoU 0.

\begin{figure*}[t]
\centering
\includegraphics{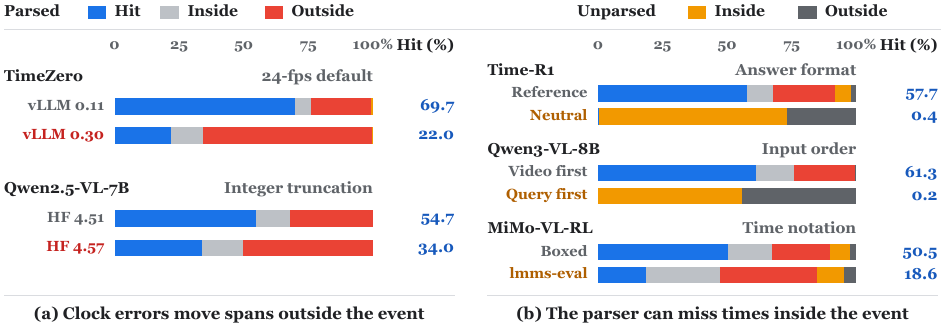}
\caption{Strict parsing outcomes on Charades-STA. Clock errors move spans outside the event. Unparsed answers can still mention a time inside it.}
\label{fig:decomp}
\end{figure*}

Each comparison in Figure~\ref{fig:decomp} varies one factor on 1,000 Charades-STA queries.
Qwen2.5-VL-7B uses 32 frames.
A strict hit requires IoU $\geq 0.5$.
Inside means the midpoint falls in the event for parsed misses, or the answer mentions a time in it for unparsed outputs.

\subsection{Parser coverage}
One author checked answers against queries and annotations.
Across 138 reference library runs, 8,439 of 82,622 misses in 138,000 answers failed to parse.
A fixed seed drew 300 misses, 15--16 unparsed and 12 parsed per model, proportional to template family and order within strata.

Of 168 unparsed answers, 24 were recoverable hits (A), 28 extractable misses (B), 115 unusable (C) and 1 ambiguous (D).
Among 132 parsed misses, 5 contained a later hit and 5 were ambiguous.
Unusable answers include single times, refusals, empty or truncated responses, box tokens and copies.

We designed the extension after reading these misses.
It recovers 23 of 29 A answers and no B, C or D answers become hits.
Five remaining answers list multiple spans and one follows an empty tag.
Among 45 gains, only Time-R1's three reference gains move over 1.0 point.
All 45 retain their sign.

\subsection{Independent annotation}
Two independent annotators outside the author team read a weighted sample of 612 answers from 11 models blind to model, template, annotation and parser output.
We use the 609 agreements ($\kappa=0.98$).
The parser finds 99.0\% of stated spans.
Of its returns, 99.7\% exactly match a stated span.
Weighted to 240,560 Charades-STA answers, annotator R@0.5 exceeds ours by 0.4 [0.1, 0.6] and the original parser's by 2.1 points.

After the audit we tested the annotators' rule of reading past empty tags.
Of 89 gains, only MiMo moves over one point.
Its reference rises from $+10.9$ to $+12.8$, W5 from $+17.3$ to $+18.9$ and W6 from $+9.9$ to $+15.2$.
The other 86 move at most 0.7.
All signs persist.

We rescored all 89 gains with five public parsers.
TimeLens preserves signs for the gains in Table~\ref{tab:pairs} and the 18-template means.
Across released checkpoints it changes 3 of 153 signs within 5.4 points of zero.
The lmms-eval parser changes 4 of 89 and 29 of 153, mostly missing spans after reasoning and some base answers on two wordings.
Our parser misses 10 to 14\% of TaRO-7B answers on one wording, lowering multi-template gains by about one point.

\subsection{Copied examples}
\label{app:copies}
Exact copies of 12.54--17.83 or 24.3--30.4 (STA query 0) count.
Rejecting them moves gains by at most 1.8 and protocol ranges by 1.6.
Also rejecting rounded copies (12 to 17 or 18\,s) costs TimeLens-8B up to 4.8 and shifts gains up to 4.6.
Other scores move at most 0.8.

TimeLens-8B rounds the example on 825 of 3,363 Charades-TL queries (base 0.1\%).
On these, recall rises from 10.5\% to 42--45\% under each of the six rewordings.
Elsewhere its gain still lags W2 ($+5.8$ versus $+11.9$).

\section{Template variation}
\label{app:template}
The gain in \sref{sec:precision} can change sign across wordings even when its mean has a narrow interval.

\subsection{Reference and rewordings}
W1--W6 and three variants (Appendix~\ref{app:protocol}) give 72 evaluations over eight models on STA queries 0--999.
We use vLLM~0.11, video first, no assistant prefix and a 2,048-token limit.
Table~\ref{tab:reference} compares lenient gains with the W1--W6 median on 1,000 STA and QVH-TL queries and full Charades-TL.
Other columns give STA gains and excess SD.
On Charades-TL and QVH-TL, concurrent reference gains differ from Table~\ref{tab:pairs} by at most 1.3.

\begin{table*}[!t]
\centering
\scriptsize
\setlength{\tabcolsep}{3pt}
\begin{tabular*}{\textwidth}{@{\extracolsep{\fill}}l*{14}{r}@{}}
\toprule
&\multicolumn{3}{c}{Reference minus median} & \multicolumn{7}{c}{Charades-STA} & \multicolumn{3}{c}{W1 variants} & \\
\cmidrule(lr){2-4}\cmidrule(lr){5-11}\cmidrule(lr){12-14}
Pair & STA & TL, all & QVH-TL & Ref. & W1 & W2 & W3 & W4 & W5 & W6 & dash & mm:ss & think & SD\\
\midrule
TimeZero & $+0.9$ & $-0.4$ & $+0.1$ & 17.2 & 15.0 & 14.2 & 16.0 & 21.0 & 16.9 & 16.7 & 14.2 & 17.1 & 25.8 & 2.2 \\
Time-R1 & $+1.8$ & $+0.3$ & $+0.4$ & 11.0 &  8.4 &  9.2 &  6.5 & 10.3 &  9.8 &  9.3 &  7.6 & 11.4 & 18.9 & 0.9 \\
VideoChat-R1 & $+0.3$ & $-1.0$ & $-0.7$ & 16.0 & 13.8 & 14.0 & 15.3 & 19.5 & 16.2 & 16.5 & 13.4 & 18.3 & 26.2 & 1.9 \\
TimeLens-8B & $-3.1$ & $-13.4$ & $+1.1$ & $-4.6$ &  1.7 &  $-6.2$ &  $-1.8$ &  $-0.5$ &  $-9.5$ &  $-1.3$ &  $-6.1$ & $-22.1$ & 13.9 & 4.0 \\
MiMo-VL-RL & $-7.3$ & $-4.1$ & $-13.2$ & 10.9 & 20.1 & 17.5 & 22.0 & 18.8 & 17.3 &  9.9 & 24.7 & 26.9 & 20.9 & 3.9 \\
\bottomrule
\end{tabular*}
\par\medskip
\begin{tabular*}{\textwidth}{@{\extracolsep{\fill}}l*{5}{rr}rrr@{}}
\toprule
 & \multicolumn{2}{c}{All} & \multicolumn{2}{c}{Correct} & \multicolumn{2}{c}{Lenient, V} & \multicolumn{2}{c}{Shared} & \multicolumn{2}{c}{W1--W6} & \multicolumn{3}{c}{REML}\\
\cmidrule(lr){2-3}\cmidrule(lr){4-5}\cmidrule(lr){6-7}\cmidrule(lr){8-9}\cmidrule(lr){10-11}\cmidrule(l){12-14}
Pair & $k$ & SD & $k$ & SD & $k$ & SD & $k$ & SD & $k$ & SD & Lenient, V & Shared & W1--W6\\
\midrule
\textsf{TZ} & 58 & 27.8 & 22 & 17.9 & 8 & 3.2 & 7 & 2.5 & 6 & 2.2 & 2.8 & 2.2 & 2.1 \\
\textsf{TR1} & 58 & 23.2 & 22 & 15.5 & 9 & 2.6 & 8 & 2.4 & 6 & 0.9 & 2.3 & 2.0 & 1.1 \\
\textsf{VC} & 58 & 27.8 & 22 & 17.9 & 8 & 3.3 & 7 & 2.3 & 6 & 1.9 & 3.0 & 2.0 & 1.6 \\
\textsf{TL} & 48 & 18.7 & 20 & 9.3 & 9 & 6.5 & 7 & 6.8 & 6 & 4.0 & 6.2 & 6.7 & 3.9 \\
\textsf{MiMo} & 16 & 10.5 & 10 & 8.7 & 3 & 10.5 & 3 & 10.5 & 6 & 3.9 & 10.5 & 10.5 & 3.8 \\
\bottomrule
\end{tabular*}

\caption{Template effects on STA gains. MiMo gains less under the reference across benchmarks. Intervals for all cells are in the released data.}
\label{tab:reference}
\end{table*}

\subsection{Variance and exchangeability}
For $k$ protocols with observed gain SD $s$, the lower panel estimates excess SD as $\sqrt{\max(0,s^2-\mathrm{E}_0s^2)}$.
To preserve correlation we resample videos jointly 2,000 times.
The subtracted term averages the variance across protocols of replicate gains minus observed gains.

The first two groups pool parsers and include \emph{each own}.
Libraries differ in 32 of 58 Qwen2.5-VL combinations.
Correct runs share vLLM~0.11, HF~4.51 or HF~5.13 with metadata.
We restrict these to lenient video-first scoring, then shared templates on vLLM~0.11. Moving both models to HF~5.13 with metadata shifts Qwen2.5-VL gains by at most 4.4 points.

Restricted maximum likelihood (REML) uses the full video covariance and agrees within 0.5 points.
We refit on joint video resamples with templates fixed.
Q-profile intervals instead treat templates as a population sample.
MiMo has just three shared templates.

We shuffle templates jointly within video. The SD of template means rejects exchangeability for each pair under shared templates ($p=0.0002$, minimum for 5,000 permutations).

\subsection{Disjoint groups}
Disagreement is the absolute difference in STA mean gains between disjoint groups of $k$ templates.
We enumerate splits of 18 rewordings except at $k=6$ (20,000 random splits).
Unless marked, scores use lenient parsing and video first on vLLM~0.11.
Claims use each paper's base (TVG-R1 without reasoning).
Ranges cover TZ, TR1 and VC.
Median Kendall $\tau$ uses eight models per pool (rank set for releases, controlled pairs for rewordings) or seven shared models ($^\ast$).
Dashes in Table~\ref{tab:disagreement} mark insufficient templates.

\begin{table*}[!t]
\centering
\scriptsize
\setlength{\tabcolsep}{3pt}
\begin{minipage}[t]{0.50\textwidth}\centering
\begin{tabular}[t]{@{}lrcccccc@{}}
\toprule
 & & & & & \multicolumn{3}{c}{p90} \\
\cmidrule(lr){6-8}
Pair & $n$ & Claim & Mean & Range & $k=3$ & $k=6$ & $k=9$ \\
\midrule
\textsf{TZ}  & 1,000 & -- & $+17.4$ & $+13.9$\,to\,$+24.1$ & 3.6 & 2.6 & 2.1 \\
\textsf{TR1} & 1,000 & -- & $+9.1$ & $+5.9$\,to\,$+12.6$ & 1.9 & 1.3 & 1.1 \\
\textsf{VC}  & 1,000 & -- & $+16.8$ & $+13.0$\,to\,$+23.9$ & 3.8 & 2.6 & 2.2 \\
\midrule
TVG-R1      & 3,720 & $+2.28$ & $-2.9$ & $-7.8$\,to\,$+3.5$ & 3.4 & 2.4 & 2.0 \\
TimeLens-7B & 3,720 & $+1.6$  & $-6.9$ & $-9.8$\,to\,$-5.3$ & 1.4 & 1.0 & 0.8 \\
\bottomrule
\end{tabular}
\end{minipage}
\hfill
\begin{minipage}[t]{0.49\textwidth}\centering
\begin{tabular}[t]{@{}cccccc@{}}
\toprule
 & \multicolumn{2}{c}{\textsf{TZ}, \textsf{TR1}, \textsf{VC}} & \textsf{TL} & \textsf{MiMo} & \\
\cmidrule(lr){2-3}\cmidrule(lr){4-4}\cmidrule(lr){5-5}
$k$ & p90 & median & p90 & p90 & $\tau$ \\
\midrule
\multicolumn{6}{@{}l}{\emph{Strict, any order, released templates}} \\
1 & 24.0--39.1 & 7.4--20.6 & 23.3 & 26.4 & 0.71 \\
3 & 14.9--22.5 & 7.0--9.5  & 13.0 & --   & 0.71 \\
\multicolumn{6}{@{}l}{\emph{Multi-template, released templates}} \\
1 & 5.4--5.8 & 3.0--4.1 & 13.4 & 19.8 & 0.93 \\
3 & 3.5--3.7 & 1.5--1.7 &  9.5 & --   & 1.00 \\
\multicolumn{6}{@{}l}{\emph{Multi-template, rewordings}} \\
1 & 3.3--6.0 & 1.1--2.4 &  9.0 & 10.2 & 1.00 \\
3 & 1.8--3.1 & 0.9--1.7 &  5.8 &  5.4 & 1.00 \\
\multicolumn{6}{@{}l}{\emph{Rewordings vs.\ released}} \\
3 & 2.5--4.6 & 1.1--2.8 &  9.8 &  4.4 & 1.00$^{*}$ \\
\bottomrule
\end{tabular}

\end{minipage}
\caption{Disagreement between groups of templates. Averaging reduces disagreement even when gains differ in sign. Intervals for all cells are in the released data.}
\label{tab:disagreement}
\end{table*}

Paired 95\% video intervals span $\pm$2.6--4.5 at 1,000 queries and $\pm$1.1--1.4 for means at 3,720.
TVG-R1's mean interval is [$-4.3$, $-1.5$].
TimeLens-7B loses on all 18 wordings without frame times.
Its release with times gains $+3.5$ on the first 1,000 queries.

\section{Literature audit}
\label{app:lit}
Few papers in Figure~\ref{fig:lit} say which settings the method and base share.

\subsection{Selection and published scores}
Eligible post-trained or training-free VTG methods use video or multimodal LLMs, claim a gain and tabulate test scores for method and untouched base.
First public versions span 2025-01-01 to 2026-09-27.
Of 45 papers (139 rows), 40 report STA (78 primary rows) and five only Charades-TL.

Table~\ref{tab:litrows} gives all codes and the 21 STA R@0.5 comparisons for Qwen2.5-VL-7B.
We use the latest arXiv tables or CVPR if unavailable.
Stars indicate training-free methods and daggers Charades-TL alone.
Base scores come from new evaluations (R), citations (C) or unclear sources (?).
\begin{table*}[!t]
\centering
\scriptsize
\setlength{\tabcolsep}{3pt}
\begin{minipage}[t]{0.615\textwidth}\centering
\begin{tabular}[t]{@{}llrrccc@{}}
\toprule
Method & Table & Base & Final & Source & Prot. & Clock \\
\midrule
TimeLens \citep{zhang2026timelens}          & 7 (v2) & 38.2  & 39.8  & R/C & C & m \\
TVG-R1 \citep{chen2025tvgr1}                & 5 (v1) & 48.18 & 50.46 & R   & I & ok \\
TEMPURA \citep{cheng2026tempura}            & 2 (v2) & 43.7  & 47.9  & ?   & S & ok \\
UG-Ground$^\ast$ \citep{kim2025ugground}    & 5 (v3) & 43.7  & 51.0  & R   & C & v \\
F2G \citep{zheng2026f2g}                    & 9 (v1) & 29.5  & 36.8  & ?   & I & ? \\
OmniVTG \citep{zheng2026omnivtg}            & 2 (v1) & 53.6  & 63.2  & ?   & S & ok \\
VideoAuto-R1 \citep{liu2026videoautor1}     & 4 (v2) & 59.6  & 70.8  & R   & C & m \\
TaRO \citep{zheng2026taro}                  & 1 (v1) & 53.6  & 64.8  & R   & D & ok \\
EvoGround \citep{jung2026evoground}         & 1 (v1) & 48.8  & 60.5  & R   & E & ok \\
SARL-STG \citep{gao2026sarlstg}             & 3 (CVPR) & 60.6 & 73.6 & ?   & S & -- \\
UniTime \citep{li2025unitime}               & 6 (v2) & 60.32 & 74.19 & ?   & I & ? \\
REZE$^\ast$ \citep{li2026reze}              & 5 (v1) & 43.17 & 59.92 & R   & E & ? \\
TempSamp-R1 \citep{li2025tempsampr1}        & 1 (v2) & 54.4  & 73.6  & ?   & D & ? \\
VITAL \citep{zhang2026vital}                & 3 (v2) & 50.3  & 72.0  & ?   & E & ok \\
ArrowGEV \citep{yu2026arrowgev}             & 1 (v2) & 38.7  & 61.6  & R   & I & -- \\
REVISOR \citep{li2026revisor}               & 5 (v3) & 33.6  & 57.3  & ?   & S & -- \\
FV-Action$^\ast$ \citep{huang2026fvaction}  & 6 (v1) & 28.41 & 56.77 & R   & C & ? \\
VideoChat-R1.5 \citep{yan2025videochatr15}  & 4 (v1) & 42.9  & 71.6  & ?   & I & ok \\
GroundVTS \citep{fan2026groundvts}          & 1 (v1) & 18.8  & 57.5  & R   & I & h \\
TempR1 \citep{wu2026tempr1}                 & 1 (v3) & 25.5  & 72.7  & ?   & S & -- \\
VideoChat-R1 \citep{li2025videochatr1}      & 1 (v5) & 24.2  & 71.7  & R   & E & ok \\
\bottomrule
\end{tabular}
\end{minipage}
\hfill
\begin{minipage}[t]{0.375\textwidth}\centering
\begin{tabular*}{\linewidth}[t]{@{\extracolsep{\fill}}lrrr@{}}
\toprule
Evidence & STA & All & Plot\\
\midrule
E Consistent & 8 & 10 & 4  \\
C Conflicting & 5 & 5 & 4  \\
I Implied run & 16 & 17 & 6  \\
D Different & 3 & 3 & 2  \\
S Unspecified & 8 & 10 & 5  \\
\midrule
\multicolumn{4}{@{}l}{\emph{Other papers by code}}\\
\end{tabular*}
\par
\begin{tabular}{@{}l>{\raggedright\arraybackslash}p{4.7cm}@{}}
E & VideoSSR, OneThinker, AdaSpark, MarkIt, MLLMs Know When (attention cues)$^\dagger$, TimeLens2$^\dagger$ \\
C & TimeThink \\
I & iMOVE, Time-R1, MUSEG, DisTime, Temporal-RLT, URPA, Video-OPD$^\dagger$, VideoTemp-o3, T2SGrid, SynRL, TimePLE \\
D & Diffusion-grounded VideoLLM \\
S & VTimeCoT, ED-VTG, OMTG$^\dagger$, TimeProVe, CAVE$^\dagger$ \\
\bottomrule
\end{tabular}
\end{minipage}
\caption{Published base and method scores with protocol codes. More papers imply a base run than explicitly confirm shared settings.}
\label{tab:litrows}
\end{table*}

We screened references and arXiv titles matching ‘temporal grounding’ or ‘video grounding’.
Abstracts matched ‘Charades-STA’ or ‘temporal grounding’ with reinforcement, GRPO, Qwen2.5-VL, R1, reward or video LLM.

Independent searches on 2026-09-30 and 2026-10-01 added eight papers.
We screened 2025--2026 ACL Anthology (including Findings and workshops), CVPR, WACV and 2025 ICCV.
We selected titles on video, time or grounding (also multimodal models for ACL) and searched full texts for Charades.
CVF workshops received title screening alone.

OpenReview covered ICLR 2025--2026 including public withdrawals and rejections, NeurIPS 2025 and ICML 2026.
Terms included Charades, Charades-STA, temporal grounding, video grounding and moment retrieval.
Of 167 papers, 12 lacked accessible PDFs.
We release queries and exclusions.

URPA \citep{hu2025urpa} and Video-OPD \citep{li2026videoopd} also matched arXiv queries.
Five required full text \citep{wu2026tempr1,yu2026arrowgev,li2026revisor,li2026adaspark,li2025imove}.
One appeared in proceedings alone \citep{gao2026sarlstg}.

\subsection{Coding shared settings}
E requires an explicit shared setting covering the base by name or through all models, baselines or evaluations, without contradiction.
C marks conflicts such as unequal frame counts.
Without a statement, a symbol, reproduction note or ablation implies a base run (I).
D marks differing settings or a cited base and S no source or details.

We prefer main tables, direct base answers and zero-shot variants per paper, checkpoint and benchmark.
STA takes precedence.
Codes include ablations and cover frames or rate, resolution or tokens, prompt, decoding, extraction, scoring and software.
Intrinsic changes such as token selection are exempt.

One author coded 37 papers from arXiv and references, recording quotes up to 40 words with page and table or section numbers.
The eight additions follow the same codebook.
Other annotators independently coded all 45 blind to those codes.
Agreement was 36 (80\%, $\kappa=0.73$, paper bootstrap 95\% CI [0.54, 0.87]).
Discussion against full texts resolved disagreements, mostly E versus I or C.

Four STA papers specify the full protocol \citep{he2026videossr,fang2026markit,jung2026evoground,li2026reze}, one lists software, prompts and scoring \citep{li2026adaspark}, and three specify only pixels \citep{li2025videochatr1} or decoding \citep{zhang2026vital,feng2025onethinker}.
TimeLens cites base mIoU and measures recall.
TimeThink cites 43.6 \citep{li2026timethink}.
VideoAuto-R1 selects budgets on test.
UG-Ground compares 64 base frames with 3~fps.
FV-Action contradicts its identical input statement.

GroundVTS's gain falls from $+38.7$ to $+11.4$ when both models run at 2~fps with all visual tokens \citep{fan2026groundvts}.
Temporal-RLT's mIoU gain falls from $+29.0$ to $+22.3$ when both get 4,096 instead of 2,048 video tokens \citep{li2025temporalrlt}.

\subsection{Timing in released code}
We checked both models at cited commits in 19 arXiv papers with Qwen2.5-VL code.
Five lack code paths or versions (?).
Dashes exclude extended searches.
None of 14 assessable papers hits the 24-fps default. “ok” indicates neither error.

TimeLens and VideoAuto-R1 (m) truncate steps just above 1\,s (about 1--3\% on typical 30-s clips).
GroundVTS (h) samples the base at 1~fps and assumes 2~fps.
UG-Ground (v) assumes 2~fps for 64 frames (speed $32/D$ for duration $D$ in seconds, median error 3\%, above 25\% on 26\% of 3{,}720 queries).

\end{document}